\documentclass{article}

\usepackage{arxiv-custom}

\usepackage[T1]{fontenc}
\usepackage[utf8]{inputenc}
\usepackage{microtype}
\usepackage{amsmath}
\usepackage{amsfonts}
\usepackage{amssymb}
\usepackage{nicefrac}
\usepackage{graphicx}
\usepackage[table]{xcolor}
\usepackage{booktabs}
\usepackage{tabularx}
\usepackage{enumitem}
\usepackage{url}

\graphicspath{{figures/}{./}}

\usepackage{natbib}

\newcommand{\PaperTitle}{DreamJEPA: Scaling Observation Fidelity from Traffic Maps to Cameras}

\newcommand{\PaperShortTitle}{DreamJEPA}

\newcommand{\PaperKeywords}{world models, joint-embedding predictive architectures, model-based reinforcement learning, autonomous driving}

\newcommand{\PaperSubject}{cs.LG}

\newcommand{\PaperAuthorList}{Mats Ole Kurz, Raphael Schwinger, Sven Tomforde}

\newcommand{\ICWMEqualContributionAuthors}{}
\newcommand{\AuthorOneName}{Mats Ole Kurz}
\newcommand{\AuthorOneAffil}{Intelligent Systems Group, Kiel University}
\newcommand{\AuthorOneOrcid}{https://orcid.org/0009-0007-2527-9078}

\newcommand{\AuthorTwoName}{Raphael Schwinger}
\newcommand{\AuthorTwoEmail}{raphael.schwinger@cs.uni-kiel.de}
\newcommand{\AuthorTwoOrcid}{https://orcid.org/0009-0001-8519-3571}

\newcommand{\AuthorThreeName}{Sven Tomforde}
\newcommand{\AuthorThreeOrcid}{https://orcid.org/0000-0002-5825-8915}

\usepackage{researchcommon}

\usepackage[acronym,nopostdot,nonumberlist]{glossaries-extra}
\makenoidxglossaries
\RestoreAcronyms
\setacronymstyle{long-short}

\newacronym{rl}{RL}{reinforcement learning}
\newacronym{mbrl}{MBRL}{model-based reinforcement learning}
\newacronym{jepa}{JEPA}{joint-embedding predictive architecture}
\newacronym{sigreg}{SIGReg}{Sketched Isotropic Gaussian Regularization}
\newacronym{rssm}{RSSM}{recurrent state-space model}
\newacronym{ema}{EMA}{exponential moving average}
\newacronym{bev}{BEV}{bird's-eye view}
\newacronym{mse}{MSE}{mean squared error}
\newacronym{kl}{KL}{Kullback--Leibler}
\newacronym{mlp}{MLP}{multilayer perceptron}
\newacronym{rms}{RMS}{root mean square}
\newacronym{silu}{SiLU}{sigmoid linear unit}
\newacronym{gpu}{GPU}{graphics processing unit}
\newacronym{knn}{kNN}{$k$-nearest neighbours}
\newacronym{umap}{UMAP}{uniform manifold approximation and projection}

\usepackage[hidelinks]{hyperref}
\usepackage{doi}
\usepackage[capitalise,noabbrev]{cleveref}

\renewcommand{\shorttitle}{\PaperShortTitle}

\hypersetup{
  pdftitle={\PaperTitle},
  pdfauthor={\PaperAuthorList},
  pdfsubject={\PaperSubject},
  pdfkeywords={\PaperKeywords},
}

\title{\PaperTitle}
\date{}   %

\usepackage{authblk}

\newbox{\orcid}\sbox{\orcid}{\includegraphics[scale=0.06]{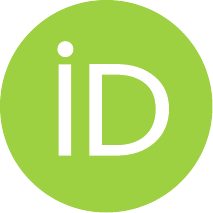}}

\ifdefined\ICWMEqualContributionAuthors
\author[1]{%
  \href{\AuthorOneOrcid}{\usebox{\orcid}~\AuthorOneName}\thanks{Equal contribution. Correspondence: \texttt{\AuthorTwoEmail}.}%
}
\author[1]{%
  \href{\AuthorTwoOrcid}{\usebox{\orcid}~\AuthorTwoName}\textsuperscript{*}%
}
\author[1]{%
  \href{\AuthorThreeOrcid}{\usebox{\orcid}~\AuthorThreeName}%
}
\affil[1]{\AuthorOneAffil}
\else
\author[1]{%
  \href{\AuthorOneOrcid}{\usebox{\orcid}~\AuthorOneName\thanks{\texttt{\AuthorOneEmail}}}%
}
\affil[1]{\AuthorOneAffil}
\fi

\begin{document}

\maketitle

\begin{abstract}

Learning a sufficient representation is a key ingredient of successful world modelling. Such a representation encodes the information that downstream tasks need and can omit detail that these tasks do not need. Joint-embedding predictive architectures (JEPAs) are a promising approach to learning such representations. They predict the embeddings of future observations instead of reconstructing the observations, so their encoder does not need to keep detail that does not help this prediction. In this work, we investigate to what extent reconstruction-free representation learning focuses on the information relevant for world modelling when the observations change from privileged 2D map renderings to camera images of 3D driving scenes. For this comparison, we introduce DreamJEPA, a DreamerV3 agent that replaces the pixel decoder with a JEPA objective, a Sketched Isotropic Gaussian Regularization (SIGReg) term, and a floor on the spread of the encoder output to learn sufficient representations for world modelling, with one configuration for all benchmarks. On 15 CarDreamer driving tasks, DreamJEPA outperforms DreamerV3 on camera observations, with an interquartile mean success rate of $68.7\%$ against $47.3\%$, while it falls behind on the simpler bird's-eye-view maps ($77.3\%$ against $88.5\%$). With the same configuration, DreamJEPA is competitive with DreamerV3 and R2-Dreamer on the 26 Atari 100k games (interquartile mean human-normalized score $0.41$ against $0.34$ and $0.47$).

\end{abstract}

\keywords{\PaperKeywords}

\providecommand{\tbd}[1]{\textcolor{red}{[TBD: #1]}}

\begin{tcolorbox}[height fill, colback=white, colframe=gray!50, arc=2pt,
  boxrule=0.6pt, valign=center, halign=center]
\begin{minipage}[c]{0.58\linewidth}
  \centering
  \includegraphics[width=\linewidth]{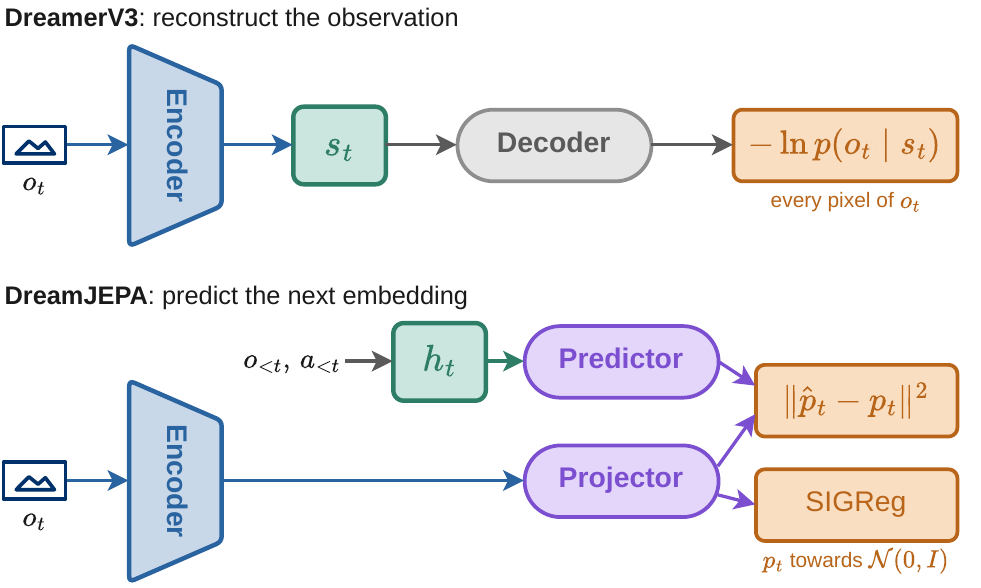}
\end{minipage}\hfill
\begin{minipage}[c]{0.4\linewidth}
  \centering
  \includegraphics[width=\linewidth]{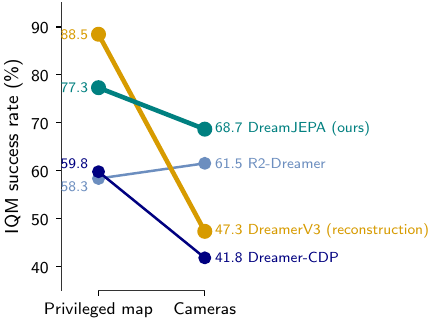}
\end{minipage}\\[8pt]
\begin{minipage}{0.96\linewidth}
  \textbf{Graphical abstract.} DreamJEPA replaces the decoder of DreamerV3 with next-embedding prediction and \gls{sigreg}. Across 15 CARLA tasks, reconstruction leads with privileged maps, and the reconstruction-free agents with a regularizer on the embedding statistics lose less with cameras than DreamerV3.
\end{minipage}
\end{tcolorbox}
\clearpage

\section{Introduction}
\label{sec:introduction}

Deep \gls{rl} has reached or exceeded human performance in Atari games, Go, StarCraft~II, and Gran Turismo \citep{mnih_human-level_2015,silver_mastering_2016,vinyals_grandmaster_2019,wurman_outracing_2022}. These agents learned in simulators, which provide experience cheaply, whereas in the real world an agent cannot collect experience online at a comparable scale \citep{dulac-arnold_challenges_2021}. Building a simulator for a real task instead requires considerable engineering effort, and a policy trained in it often fails to transfer to the real system, because the simulator does not reproduce that system exactly \citep{tobin_domain_2017,zhao_sim-to-real_2020}. Learning a world model, which predicts how the environment evolves under the agent's actions, is a promising alternative \citep{lecun_path_2022}, because the agent can then learn its behaviour from predicted rather than real experience \citep{ha_world_2018,hafner_mastering_2025}.

Representation learning is a key ingredient of a world model, because the learned representation is the input of the dynamics model and policy model. Many world models learn this representation by reconstructing the observation, as DreamerV3 does with a pixel decoder \citep{hafner_mastering_2025}. Reconstruction requires the representation to encode every detail the decoder must render, whether or not the control problem depends on it \citep{zhang_learning_2021}. For a driving agent, these details include the colour and shape of other vehicles, the texture of buildings, and the weather, while the decision to merge depends on the position and motion of the neighbouring vehicles. In a camera image, such a vehicle may cover a few pixels, while the task-irrelevant detail covers most of the image.

\Glspl{jepa} avoid this requirement by computing the loss in representation space. They predict the embedding of a target observation instead of its pixels \citep{lecun_path_2022,assran_self-supervised_2023}, so the encoder does not need to keep detail that does not help this prediction. Without a reconstruction target, however, the encoder can collapse to a trivial solution and map different observations to the same embedding, so that the next embedding is predicted without error \citep{jing_understanding_2022}.
Existing decoder-free Dreamer variants prevent collapse with prototypes, a stop-gradient, or redundancy reduction \citep{deng_dreamerpro_2022,morihira_r2-dreamer_2026,hauri_dreamer-cdp_2026,bredis_next_2026}. \Gls{sigreg} instead regularizes the distribution of the embeddings towards an isotropic Gaussian, without a target network \citep{balestriero_lejepa_2025}. It has trained a world model on offline trajectories \citep{maes_leworldmodel_2026} and model-free agents online \citep{pasand_stable_2026}, and a similar regularizer has trained an agent in imagination on top of a frozen vision-language model \citep{li_vision-language_2026}. To our knowledge, \gls{sigreg} has not yet trained an observation encoder jointly with a policy learned in imagination.

In this work, we study empirically how pixel reconstruction and next-embedding prediction compare as training signals of a world model when the observation changes from a privileged map to cameras. For this comparison, we introduce DreamJEPA, a \gls{mbrl} agent that replaces the pixel decoder of DreamerV3 with a \gls{jepa} objective (\cref{sec:method}). A predictor estimates the next embedding from the recurrent state alone, and \gls{sigreg} on a projection of the embeddings prevents collapse without a target network. Two further terms support this objective. A linear grounding head predicts the current embedding from the posterior state, motivated by the fidelity term that R2-Dreamer derives its loss from~\citep[App.~A]{morihira_r2-dreamer_2026}, and a variance floor penalizes every embedding dimension whose standard deviation over the batch falls below a threshold \citep{bardes_vicreg_2022}.

We compare DreamJEPA with DreamerV3 and the decoder-free variants R2-Dreamer and Dreamer-CDP \citep{morihira_r2-dreamer_2026,hauri_dreamer-cdp_2026} on 15 CARLA driving tasks \citep{dosovitskiy_carla_2017,gao_cardreamer_2025}, observed either through a privileged \gls{bev} map or through four cameras (\cref{fig:observation-levels}). With cameras, DreamJEPA reaches the highest success rate, whereas with \gls{bev}, reconstruction-based DreamerV3 leads. We conjecture that reconstruction is the stronger learning signal when the observation contains little task-irrelevant detail. On the visually simpler Atari 100k benchmark \citep{kaiser_model_2020}, DreamJEPA remains competitive with DreamerV3, R2-Dreamer, and NE-Dreamer (\cref{sec:atari}). Probes of the latent states show that, with cameras, the route can be read from DreamJEPA's posterior and imagined states but hardly from DreamerV3's, whereas DreamerV3's camera latent instead encodes the task-irrelevant weather more accurately (\cref{sec:probing}). Our contributions can be summarized as follows:

\begin{callout}{Contributions}
\begin{enumerate}[leftmargin=*,itemsep=2pt,topsep=2pt]
\item A controlled comparison of reconstruction-based and reconstruction-free world models on 15 CARLA driving tasks with privileged maps and with cameras. On these tasks, reconstruction-free learning with \gls{sigreg} gives the highest success rate with cameras, and reconstruction gives the highest with maps (\cref{sec:carla}). %
\item DreamJEPA, the reconstruction-free world model of this comparison, which combines next-embedding prediction with \gls{sigreg} and a variance floor and trains online with a policy learned in imagination (\cref{sec:method}).
\item A probing analysis of the latent states, which shows that with cameras the route can be read from DreamJEPA's latent states but hardly from DreamerV3's, and the weather more accurately from DreamerV3's (\cref{sec:probing}).
\end{enumerate}
\end{callout}

\clearpage
\section{Related Work}
\label{sec:related-work}

\begin{table}[t]
\centering
\footnotesize
\setlength{\tabcolsep}{3pt}
\renewcommand{\arraystretch}{1.15}
\definecolor{headerblue}{RGB}{214,230,245}
\definecolor{maincolor}{HTML}{003D86}
\definecolor{phase1}{HTML}{2ECC71}
\definecolor{phase3}{HTML}{E74C3C}
\def\thd#1{\textbf{#1}}
\def\yes{\textcolor{phase1!55!black}{$\checkmark$}}
\def\no{\textcolor{phase3!75!black}{$\times$}}
\def\bubble#1#2{\tikz[baseline=(X.base)] \node[fill=#1!20, rounded corners=2pt, inner sep=1.5pt] (X) {#2};}
\def\disc{\bubble{blue}{Discrete}}
\def\cont{\bubble{olive}{Continuous}}
\caption{Reconstruction-free Dreamer variants. $\mathrm{sg}()$ denotes stop-gradient. Aug. denotes augmentation (masking for HRSSM). LR asym. means the sequence model learns at a higher rate than the encoder.}
\label{tab:related}
\begin{tabularx}{\textwidth}{%
    >{\raggedright\arraybackslash}p{2.2cm}
    >{\raggedright\arraybackslash\hsize=1.2\hsize}X
    >{\raggedright\arraybackslash\hsize=0.8\hsize}X
    >{\centering\arraybackslash}p{1.15cm}
    >{\centering\arraybackslash}p{0.65cm}
    l}
\toprule
\rowcolor{headerblue}
\thd{Model} & \thd{Training signal} & \thd{Collapse prevention}
  & \thd{Target} & \thd{Aug.} & \thd{Control} \\
\midrule
\rowcolor{gray!12}
DreamerV3 & \bubble{red}{Reconstruction}
  & \bubble{red}{Decoder} & -- & \no & \disc\ \cont \\
\midrule
Contrastive WM & \bubble{orange}{Contrastive} Deep InfoMax
  & \bubble{orange}{Negatives} & Trained & \no & \cont \\
\cmidrule{1-6}
DreamerPro & \bubble{yellow}{Prototypes} SwAV-style
  & \bubble{yellow}{Uniform assign.} \bubble{violet}{EMA} & $\mathrm{sg}()$ & \yes & \disc\ \cont \\
\cmidrule{1-6}
MuDreamer & \bubble{brown}{Task signals} reward, value, cont., action
  & \bubble{brown}{Batch norm} & -- & \no & \disc\ \cont \\
\cmidrule{1-6}
HRSSM & \bubble{lime}{Alignment} masked--raw, bisimulation
  & \bubble{violet}{EMA} & $\mathrm{sg}()$ & \yes & \cont \\
\cmidrule{1-6}
R2-Dreamer & \bubble{lime}{Alignment} embedding--latent
  & \bubble{teal}{$\mathrm{sg}()$} \bubble{green}{Barlow Twins} & $\mathrm{sg}()$ & \no & \cont \\
\cmidrule{1-6}
NE-Dreamer & \bubble{cyan}{Next embedding} from $(h_{\le t}, z_{\le t}, a_{\le t})$
  & \bubble{teal}{$\mathrm{sg}()$} \bubble{green}{Barlow Twins} & $\mathrm{sg}()$ & \no & \disc\ \cont \\
\cmidrule{1-6}
Dreamer-CDP & \bubble{cyan}{Next embedding} from $h_t$, cosine
  & \bubble{teal}{$\mathrm{sg}()$} \bubble{pink}{LR asym.} & $\mathrm{sg}()$ & \no & \disc \\
\midrule
\textbf{DreamJEPA} & \bubble{cyan}{Next embedding} from $h_t$, MSE
  & \bubble{maincolor}{SIGReg} \bubble{green}{Var.\ floor} & Trained & \no & \disc \\
\bottomrule
\end{tabularx}
\end{table}

\paragraph{Collapse in self-predictive learning.}
A \gls{jepa} learns by predicting one representation from another. In a temporal model, a constant encoder can make the prediction error zero for every transition. Self-supervised methods prevent this with an asymmetric target, a stop-gradient with or without an \gls{ema} encoder \citep{grill_bootstrap_2020,chen_exploring_2021,assran_self-supervised_2023}, or with a penalty on the batch statistics of the embeddings \citep{zbontar_barlow_2021,bardes_vicreg_2022}. Agents outside the Dreamer line train their latent state to predict the encodings of future observations, either as an auxiliary loss against a target encoder \citep{schwarzer_data-efficient_2021,schwarzer_bigger_2023} or as the training signal of a world model used for planning \citep{ye_mastering_2021,hansen_td-mpc2_2024}. For linear encoders and dynamics trained on the prediction loss alone, \citet{ni_bridging_2024} show that a stop-gradient on the target preserves the rank of the representation, and they observe that training both sides can lose rank in experiments. DreamJEPA trains both sides and relies on \gls{sigreg} to prevent this loss of rank, and its agent learns in imagination rather than by planning.

\paragraph{Reconstruction-free Dreamer variants.}
DreamerV3 trains its latent state by predicting observations, rewards, and episode continuation, and by matching a dynamics prior to an observation-conditioned posterior \citep{hafner_mastering_2025}. In the first Dreamer, reconstruction outperformed a contrastive objective and reward prediction alone on most tasks \citep{hafner_dream_2020}. Reconstruction-free variants (\cref{tab:related}) keep the \gls{rssm} and the actor--critic but replace the decoder with another training signal and collapse prevention \citep{li_contrastive_2026,deng_dreamerpro_2022,burchi_mudreamer_2024,sun_learning_2024,morihira_r2-dreamer_2026,bredis_next_2026,hauri_dreamer-cdp_2026}. Like Dreamer-CDP, DreamJEPA predicts the next embedding from the recurrent state, but its loss also trains the target, and \gls{sigreg} and a variance floor replace the stop-gradient. NE-Dreamer also predicts the next embedding, but with a causal transformer over past model states and actions, a Barlow Twins loss, and a stop-gradient on the target \citep{bredis_next_2026}. DreamJEPA instead predicts from the recurrent state alone, uses \gls{sigreg}, and trains the target. Its linear grounding head ties the posterior to the current embedding, similar to the invariance term of R2-Dreamer.
\paragraph{Regularizing the embedding distribution.}
LeJEPA regularizes embeddings towards an isotropic Gaussian using random one-dimensional projections \citep{balestriero_lejepa_2025}. LeWorldModel applies \gls{sigreg} to a world model trained offline that plans towards goal observations in latent space \citep{maes_leworldmodel_2026}, and \citet{pasand_stable_2026} add \gls{sigreg} to model-free agents in online \gls{rl}. \citet{liu_temporally_2026} find that \gls{sigreg} on the whole latent favours temporally persistent variation over the frame-to-frame residual, and apply it to temporally centred residuals instead. DreamJEPA trains its encoder with \gls{sigreg} jointly with a policy that collects its own data and learns from imagined rewards. Unlike the deterministic predictor of LeWorldModel, it keeps the categorical prior and posterior of DreamerV3, so that imagination can sample one of several possible next states.

\paragraph{World models for driving.}
We compare driving world models by their input (\gls{bev} maps, cameras, or other sensors) and by their reconstruction target (the input, a \gls{bev} mask, or none). Think2Drive encodes and reconstructs a privileged \gls{bev} raster of surrounding agents, the map, and traffic lights \citep{li_think2drive_2024}, and AdaWM pretrains a world model on such input before adapting it \citep{wang_adawm_2025}. SEM2 encodes a front camera and LiDAR and decodes a ground-truth semantic \gls{bev} mask \citep{gao_enhance_2024}, and Raw2Drive encodes multi-view cameras and decodes \gls{bev} masks, guided by a privileged world model \citep{yang_raw2drive_2025}. The decoder-free HanoiWorld encodes top-down RGB images with a pretrained, frozen V-JEPA~2 encoder \citep{dat_hanoiworld_2026}, and LIDAR-AD encodes LiDAR-like ranges, the ego state, and route signals \citep{liu_lidar-ad_2026}. DreamJEPA encodes a privileged \gls{bev} map or four cameras with route waypoints and the ego speed, and decodes neither the observation nor a \gls{bev} mask, but learns by predicting the next embedding.
\section{DreamJEPA}
\label{sec:method}

\begin{figure}[t]
  \centering
  \includegraphics[width=\linewidth]{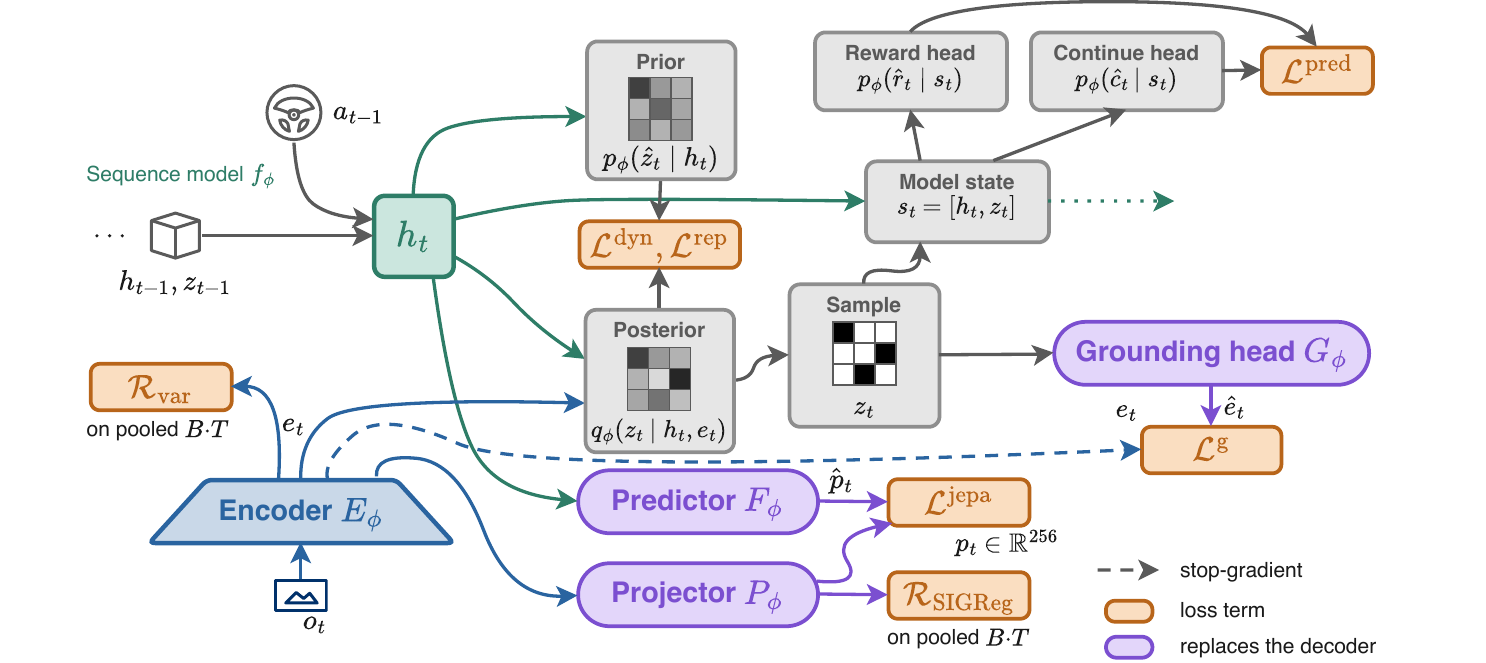}
  \caption{The DreamJEPA world model. The pixel decoder of DreamerV3 is replaced by a predictor of the projected embedding $p_t$, \gls{sigreg} on the pooled projections, a linear grounding head, and a variance floor on the encoder output. The reward and continue heads predict from the model state $s_t$ as in DreamerV3. The networks and their outputs are those of \eqref{eq:components}, and the loss terms those of \eqref{eq:dreamjepa}.}
  \label{fig:method}
\end{figure}

DreamJEPA is a \gls{mbrl} agent that learns a world model without reconstructing its observations, and learns its behaviour from trajectories imagined with this model. It keeps the \gls{rssm} and the actor--critic of DreamerV3 \citep{hafner_mastering_2025} and replaces the pixel decoder with a \gls{jepa} objective (\cref{fig:method}). A predictor estimates the projected embedding of the next observation from the recurrent state, which summarizes the past observations and actions, and is trained to match the projection computed from the actual next observation. \Gls{sigreg} regularizes the projected embeddings towards an isotropic Gaussian to discourage collapse. Without a decoder, the reward and continuation heads supervise the current posterior state, and the next-embedding loss supervises it through the recurrent update. To encourage the posterior to encode the current embedding, we add a linear grounding head that predicts this embedding from the posterior sample. A variance floor keeps the encoder output from shrinking by penalizing every embedding dimension whose spread over the batch falls below a threshold. We formalize the algorithm next, and \cref{alg:dreamjepa} lists the complete training loop.

\subsection{Components}
\label{sec:components}

DreamJEPA consists of a world model with parameters $\phi$, an actor with parameters $\theta$, and a critic with parameters $\psi$. The world model comprises the \gls{rssm} and the reward and continuation heads of DreamerV3, together with three \gls{jepa} modules that operate in embedding space (\cref{fig:method}).
\begin{equation}
  \renewcommand{\arraystretch}{1.15}
  \begin{array}[t]{@{}r@{\;}l@{}}
    \text{RSSM} & \left\{\begin{array}{@{}l@{\;\;}l@{}}
      \text{Sequence model:} & h_t = f_\phi(h_{t-1}, z_{t-1}, a_{t-1}) \\
      \text{Encoder:}        & e_t = E_\phi(o_t) \\
      \text{Posterior:}      & z_t \sim q_\phi(z_t \mid h_t, e_t) \\
      \text{Prior:}          & \hat z_t \sim p_\phi(\hat z_t \mid h_t)
    \end{array}\right. \\[2.4em]
    \text{Heads} & \left\{\begin{array}{@{}l@{\;\;}l@{}}
      \text{Reward:}   & p_\phi(r_t \mid s_t) \\
      \text{Continue:} & p_\phi(c_t \mid s_t)
    \end{array}\right.
  \end{array}
  \qquad
  \begin{array}[t]{@{}r@{\;}l@{}}
    \text{JEPA} & \left\{\begin{array}{@{}l@{\;\;}l@{}}
      \text{Projector:}      & p_t = P_\phi(e_t) \\
      \text{Predictor:}      & \hat p_t = F_\phi(h_t) \\
      \text{Grounding head:} & \hat e_t = G_\phi(z_t)
    \end{array}\right. \\[1.8em]
    \text{Actor--critic} & \left\{\begin{array}{@{}l@{\;\;}l@{}}
      \text{Actor:         }  & a_t \sim \pi_\theta(a_t \mid s_t) \\
      \text{Critic:} & v_\psi(s_t)
    \end{array}\right.
  \end{array}
  \label{eq:components}
\end{equation}
The model state $s_t=[h_t,z_t]$ concatenates the deterministic recurrent state $h_t$ and the categorical latent $z_t$. The posterior samples $z_t$ from $h_t$ and the encoder output $e_t$, and the prior samples $\hat z_t$ from $h_t$ alone. The projector maps $e_t$ to a lower-dimensional projection $p_t$, which serves as the prediction target and the input to \gls{sigreg}. The predictor reads only $h_t$, which summarizes $o_{<t}$ and $a_{<t}$ within the episode, so it predicts the projection of $o_t$ from the preceding observations and actions. The grounding head is linear and predicts $e_t$ from the posterior sample $z_t$.

\subsection{World-model learning}
\label{sec:wm-learning}

All world-model parameters $\phi$ are trained together on $B$ replayed sequences of length $T$.

\paragraph{Encoder learning.}
Without a decoder, the encoder learns from the prediction of the next projected embedding. The predictor estimates $p_t$ from the history with the squared error
\begin{equation}
  \mathcal{L}^{\text{jepa}}_t = \tfrac{1}{D_p}\bigl\lVert F_\phi(h_t) - p_t \bigr\rVert_2^2 ,
  \label{eq:jepa}
\end{equation}
where $D_p$ is the dimension of $p_t$. The target $p_t$ has no stop-gradient, so the term trains the predictor and the sequence model to make the prediction, and the projector and the encoder towards embeddings that the history can predict, as in LeWorldModel \citep{maes_leworldmodel_2026}. It also reaches the encoder through earlier steps, because $h_t$ depends on $z_{t-1}$, which the posterior samples from $e_{t-1}$ with straight-through gradients. The loss also includes episode-start observations (\cref{app:wm-implementation}). The prediction term thus encourages $z_t$ to encode information that helps predict later embeddings through $h_{t+1}$. To encourage linear recovery of the current embedding, the grounding term predicts the encoder output from the posterior sample with the head $G_\phi$
\begin{equation}
  \mathcal{L}^{\text{g}}_t = \tfrac{1}{D}\bigl\lVert G_\phi(z_t) - \mathrm{sg}(e_t) \bigr\rVert_2^2 ,
  \label{eq:grounding}
\end{equation}
where $\mathrm{sg}$ is the stop-gradient and $D$ the dimension of $e_t$. Because the stop-gradient acts only on the target $e_t$, the gradient of \eqref{eq:grounding} updates the grounding head $G_\phi$ and, through the straight-through sample $z_t$, the posterior network $q_\phi$ and the encoder $E_\phi$, whose output $e_t$ is an input of the posterior.

\paragraph{Collapse prevention.}
If the encoder mapped every observation to the same embedding, the predictor could make \eqref{eq:jepa} zero. \Gls{sigreg} penalizes this collapse by regularizing the projections towards an isotropic Gaussian \citep{balestriero_lejepa_2025}. It projects the pooled batch $Z$ of all $N=BT$ projections onto $M$ random unit directions $u_k$ and tests the samples along every direction against $\mathcal{N}(0,1)$.
\begin{equation}
  \mathcal{R}_{\text{SIGReg}}(Z) = \frac{1}{M}\sum_{k=1}^{M} \mathcal{T}(Z u_k),
  \qquad
  \mathcal{T}(x) = N \int_{-3}^{3} \bigl|\hat\varphi_x(\tau) - e^{-\tau^2/2}\bigr|^2 w(\tau)\,\mathrm{d}\tau .
  \label{eq:sigreg}
\end{equation}
Here $\mathcal{T}$ is the Epps--Pulley statistic, $\hat\varphi_x$ is the empirical characteristic function of the $N$ projected samples, and $w$ is a Gaussian window. \Gls{sigreg} trains the projector and, through it, the encoder. Batch normalization in the projector makes the projections less sensitive to the scale of $e_t$. The encoder output can therefore shrink while the projections remain spread out. On Atari, the spread of $e_t$ without a further term is about half as large as with a floor (\cref{tab:var-floor}). To keep $e_t$ spread out, we use a variance floor based on the variance term of VICReg \citep{bardes_vicreg_2022}. A hinge loss penalizes every dimension $d$ of $e_t$ whose standard deviation $\sigma_d$ over the pooled batch falls below the floor $\gamma_{\text{var}}$.
\begin{equation}
  \mathcal{R}_{\text{var}}\bigl(\{e_t\}\bigr) = \frac{1}{D}\sum_{d=1}^{D} \max\bigl(0,\ \gamma_{\text{var}} - \sigma_d\bigr).
  \label{eq:var}
\end{equation}
We set $\gamma_{\text{var}}$ below the value of $1$ used in VICReg and compute $\sigma_d$ with a variance stabilizer (\cref{app:wm-implementation}).

\paragraph{Dynamics prediction.}
The sequence model, the prior, and the heads follow the DreamerV3 objectives for dynamics, reward, and continuation. The prediction loss trains the heads to predict the reward and episode continuation from the posterior state $s_t$. We use two-hot cross-entropy $\ell_{\text{2hot}}$ for the reward and Bernoulli cross-entropy for continuation, with $c_t=0$ at terminal states and $c_t=1$ otherwise. The dynamics loss trains the prior to match the posterior, and the representation loss trains the posterior to match the prior. Each applies a stop-gradient to the distribution it uses as a target. Both \gls{kl} losses use the unmixed categorical distributions $q_\phi^\circ$ and $p_\phi^\circ$ and have a lower bound of one nat (\cref{app:wm-implementation}).
\begin{equation}
  \begin{aligned}
    \mathcal{L}^{\text{pred}}_t &= \ell_{\text{2hot}}\bigl(r_t, p_\phi(\cdot\mid s_t)\bigr) - \ln p_\phi(c_t\mid s_t), \\
    \mathcal{L}^{\text{dyn}}_t &= \max\bigl(1, \mathrm{KL}\bigl[\mathrm{sg}(q_\phi^\circ(\cdot\mid h_t,e_t)) \,\Vert\, p_\phi^\circ(\cdot\mid h_t)\bigr]\bigr), \\
    \mathcal{L}^{\text{rep}}_t &= \max\bigl(1, \mathrm{KL}\bigl[q_\phi^\circ(\cdot\mid h_t,e_t) \,\Vert\, \mathrm{sg}(p_\phi^\circ(\cdot\mid h_t))\bigr]\bigr).
  \end{aligned}
  \label{eq:dreamjepa-dynamics}
\end{equation}
The sequence model receives gradients from these losses through $h_t$ and from the projected-embedding prediction in \eqref{eq:jepa}.

\paragraph{World-model loss.}
The world-model loss averages the weighted per-step terms over all sequences and time steps, then adds the two regularizers of the pooled batch.
\begin{equation}
  \begin{split}
  \mathcal{L}_{\text{WM}}(\phi)
  = {} & \frac{1}{BT}\sum_{b,t} \Bigl( \beta_{\text{pred}}\mathcal{L}^{\text{pred}}_t + \beta_{\text{dyn}}\mathcal{L}^{\text{dyn}}_t + \beta_{\text{rep}}\mathcal{L}^{\text{rep}}_t + \beta_{\text{jepa}}\mathcal{L}^{\text{jepa}}_t + \beta_{\text{g}}\mathcal{L}^{\text{g}}_t \Bigr) \\
  & + \beta_{\text{sig}}\, \mathcal{R}_{\text{SIGReg}}\bigl(\{p_t\}_{B\times T}\bigr)
  + \beta_{\text{var}}\, \mathcal{R}_{\text{var}}\bigl(\{e_t\}_{B\times T}\bigr).
  \end{split}
  \label{eq:dreamjepa}
\end{equation}
The sequence index $b$ is implicit in the per-step terms and in $p_t$ and $e_t$. We set $\beta_{\text{pred}}=1$, the other weights are given in \cref{tab:configs,tab:hyperparameters}.

\subsection{Actor--critic learning}
\label{sec:ac-learning}

The actor and the critic learn from imagined trajectories as in DreamerV3 \citep{hafner_mastering_2025}. From every posterior state of the replayed batch, the world model rolls out $H$ steps with the prior and actions from the actor. Its heads give a scalar reward estimate $\hat r_t$ and a continuation probability $\hat c_t$ at each imagined state $s_t$. The critic learns the $\lambda$-return
\begin{equation}
  R^{\lambda}_t = \hat r_{t+1} + \gamma\, \hat c_{t+1} \bigl( (1-\lambda)\, v_\psi(s_{t+1}) + \lambda R^{\lambda}_{t+1} \bigr),
  \qquad R^{\lambda}_H = v_\psi(s_H).
  \label{eq:lambda-return}
\end{equation}
The actor uses REINFORCE with an entropy bonus and scales the advantage by a running estimate of the range between the 5th and 95th percentiles of the returns. Both losses weight each imagined step by cumulative discounted continuation. The critic also learns to match the prediction of an \gls{ema} copy of itself. We apply a stop-gradient to the imagined states. On Atari, the critic also learns from replayed states, and this loss updates the world model (\cref{app:actor-critic-details}).

\section{Experiments}
\label{sec:experiments}

\begin{figure}[t]
  \centering
  \includegraphics[width=0.9\linewidth]{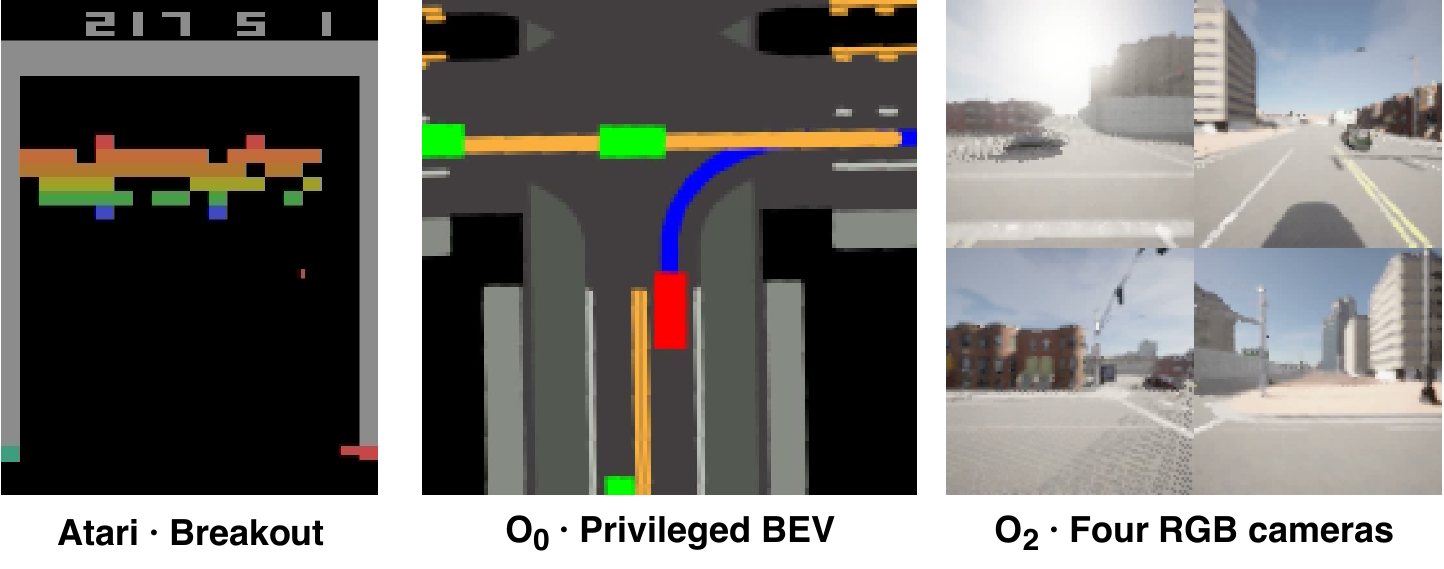}
  \caption{Observations of the two benchmarks: a frame of the Atari game Breakout, and the privileged map (O0) and the four cameras (O2) of CARLA at the same junction.}
  \label{fig:observation-levels}
\end{figure}

\subsection{Experimental setup}
\label{sec:setup}

\paragraph{Agents.}
We compare DreamJEPA with DreamerV3 \citep{hafner_mastering_2025}, R2-Dreamer \citep{morihira_r2-dreamer_2026}, and Dreamer-CDP \citep{hauri_dreamer-cdp_2026} on CARLA, and with DreamerV3, R2-Dreamer, and NE-Dreamer \citep{bredis_next_2026} on Atari 100k. We run every agent in one code base with the same backbone, training budget, and evaluation, so the agents differ in the world-model objective and its settings, such as the separate encoder and dynamics learning rates of Dreamer-CDP (\cref{app:hyperparameters}). DreamJEPA uses the same loss configuration, which includes the variance floor, on both benchmarks (\cref{tab:configs}). See \cref{app:method-details} for details. The variant without the floor, which we first selected on CARLA, appears only in the ablations. We did not tune the baselines. On CARLA, all agents use the 2023 DreamerV3 configuration of CarDreamer (\cref{app:hyperparameters}).

\paragraph{CARLA tasks.}
We use the CarDreamer interface to CARLA with its reward and 15 discrete actions, three accelerations by five steering angles\footnote{\url{https://github.com/ucd-dare/CarDreamer/blob/1601324/car_dreamer/configs/common.yaml}} \citep{gao_cardreamer_2025}. The 15 tasks are left and right turns at three difficulties, lane merge, four-lane driving, overtaking, a roundabout, traffic lights, a stop sign, open navigation on random $200$\,m routes, and multi-route versions of lane merge and the hard right turn. Per episode, the multi-route lane merge samples one of five on-ramps in Town04, and the multi-route right turn one of 25 right turns at 15 junctions in Town03. Each agent trains for 200k environment steps at $10$\,Hz with three seeds per task.

\paragraph{Observation levels.}
We compare agents on two observation levels with CarDreamer. O0 is CarDreamer's privileged $128\times128$ \gls{bev}, which includes the planned paths of other vehicles. O2 replaces the map with four $96\times96$ RGB camera images, concatenated along channels, together with ten ego-relative route waypoints and the ego speed, and samples one of five weather presets per episode~(\cref{fig:observation-levels}).

\paragraph{Metrics.}
After training, the frozen policy drives for 50k steps (about 300 episodes) with sampled actions. We report the success rate, the fraction of episodes that reach the destination, and the driving score of the CARLA Leaderboard 2.0\footnote{\url{https://leaderboard.carla.org/evaluation_v2_0/}}, which multiplies route completion by a penalty for each infraction. CarDreamer ends an episode at the first collision or lane exit. We aggregate the scores of the 15 tasks and three seeds with the interquartile mean and $95\%$ stratified bootstrap confidence intervals, and show performance profiles over runs \citep{agarwal_deep_2021}.

\subsection{CARLA: from maps to cameras}
\label{sec:carla}

\begin{figure}[t]
  \centering
  \includegraphics[width=\linewidth]{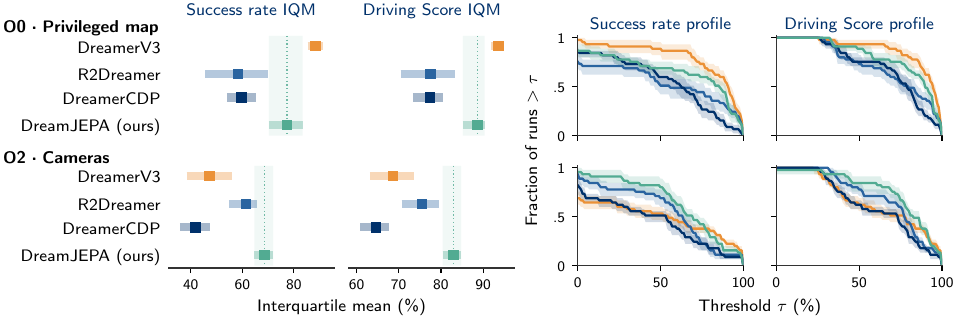}
  \caption{Interquartile mean success rate and driving score over 15 CARLA tasks with three seeds each, with 95\% stratified bootstrap intervals (left), and the fraction of runs above each score (right). Band and dotted line: DreamJEPA.}
  \label{fig:carla-suite}
\end{figure}

With the privileged map, DreamerV3 achieves the highest success rate and driving score, followed by DreamJEPA. With cameras, DreamJEPA and R2-Dreamer outperform DreamerV3 (\cref{fig:carla-suite}). The switch to cameras reduces the performance of DreamerV3 the most, reduces that of DreamJEPA only slightly, and leaves the success rate of R2-Dreamer almost unchanged. The change in the difference between DreamJEPA and DreamerV3 from maps to cameras has a $95\%$ interval that excludes zero, and DreamJEPA outperforms DreamerV3 on a minority of the tasks with maps and on a majority with cameras (\cref{tab:carla-interaction}). Since the agents share the backbone, the training budget, and the evaluation, we attribute this difference to the world-model objective. A regularized embedding objective makes the agent less sensitive to the observation level than pixel reconstruction does. In our runs, removing the decoder alone is not sufficient. Dreamer-CDP, which predicts the next embedding with a stop-gradient but without a distributional regularizer, has the lowest interquartile mean of the four agents on cameras. DreamJEPA attains the highest interquartile mean on cameras for both metrics, and its performance profiles lie above those of the other agents at most thresholds. Per task, the success rate of DreamerV3 decreases most on open navigation, four-lane driving, the roundabout, and the medium and hard turns, on all of which DreamJEPA achieves a higher success rate with cameras (\cref{tab:per-task-success}). Conversely, DreamJEPA has a lower success rate than DreamerV3 on overtaking with cameras, and with maps it rarely succeeds on the roundabout, four-lane driving, and open navigation. No agent reliably solves the multi-route right turn.

\subsection{Probing the latent state}
\label{sec:probing}

We probe the frozen world models of DreamerV3, R2-Dreamer, and DreamJEPA with maps and with cameras, three seeds each, on open navigation and the medium left and right turns, three of the seven tasks on which DreamerV3's success rate falls by more than $40$ percentage points from maps to cameras. Every model filters the same recorded episodes with its own \gls{rssm}, and we fit linear and \gls{mlp} probes on $70\%$ of the episodes, from the encoder output through the posterior and the prior to the states imagined $1.5$\,s ahead with the recorded actions. An untrained world model serves as a reference (\cref{app:qualitative}).

\begin{figure}[t]
  \centering
  \includegraphics[width=\linewidth]{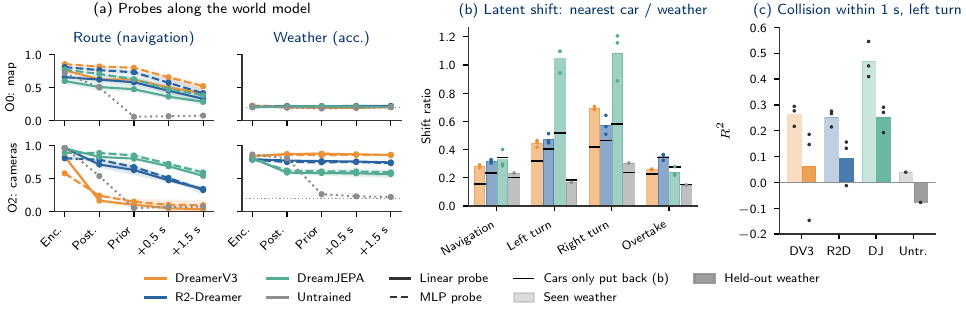}
  \caption{Probes of the frozen world models. (a) Linear and \gls{mlp} probes from the encoder output to $1.5$\,s of imagination: $R^2$ of the route on open navigation, and accuracy of the weather preset over open navigation and the medium turns (chance dotted). (b) Shift of the O2 latent when the nearest vehicle is removed from a frozen scene, over the shift when the weather changes. (c) $R^2$ of a linear probe on the O2 posterior for a collision within $1$\,s on the medium left turn, under the four weather presets it was fitted on and under the fifth. Mean over three seeds, with the seeds as bands or dots.}
  \label{fig:probes}
\end{figure}

\paragraph{Route.} With cameras, the route can be read from DreamJEPA's latent states but hardly from DreamerV3's (\cref{fig:probes}a). On open navigation, a linear probe reads the route from DreamerV3's camera encoder output, but from its posterior less accurately than from the untrained network's, and after $1.5$\,s of imagination hardly at all. From DreamJEPA, it reads the route from the posterior and after $1.5$\,s of imagination more accurately than from any other agent, with R2-Dreamer in between. With maps, the three agents reach similar route scores, so the gap arises with the cameras. DreamerV3's camera policy is also barely sensitive to the route under occlusion, unlike those of DreamJEPA and R2-Dreamer (\cref{app:qual-attribution}). This is consistent with DreamerV3 driving but rarely reaching the destination with cameras (\cref{tab:per-task-success}). We hypothesize that the pixel loss over four cameras outweighs the 21 route and speed inputs, whereas a decoder-free objective requires the latent to encode an input only as far as it predicts the next embedding. We have not tested this causally.

\paragraph{Weather and traffic.} DreamJEPA's camera latent encodes the weather less accurately than those of the other agents, and on the turns it separates the traffic more clearly from the weather (\cref{fig:probes}). On the turns, a linear probe reads the weather preset almost perfectly from DreamerV3's camera posterior, slightly less accurately from those of R2-Dreamer and the untrained network, and least accurately from DreamJEPA's. On open navigation, the weather is harder to read from every agent, with DreamerV3 again highest and DreamJEPA lowest (\cref{app:qual-probes}). When the nearest vehicle is removed from a frozen scene on the turns, DreamJEPA's latent changes about as much as under a change of weather, and DreamerV3's less (\cref{fig:probes}b). Part of this difference comes from a higher sensitivity of DreamJEPA's latent to small changes of the scene, as the renders with the vehicles only put back show. Under a held-out weather preset, the collision probe on the left turn becomes less accurate for every agent, and for DreamerV3 it hardly predicts collisions any more (\cref{fig:probes}c). The counterfactuals do not separate the agents on open navigation and overtaking. On overtaking, where DreamerV3 succeeds with cameras and DreamJEPA mostly fails, DreamerV3's latent encodes the weather as well, so the weather alone does not predict failure (\cref{app:qual-overtake}).

\subsection{Atari 100k}
\label{sec:atari}

Atari 100k tests sample efficiency on the Arcade Learning Environment \citep{bellemare_arcade_2013} by limiting each agent to 100k environment steps \citep{kaiser_model_2020}. We run DreamJEPA with the configuration of \cref{tab:configs}, our DreamerV3, and R2-Dreamer on all 26 games with three seeds, and NE-Dreamer with two, and report the mean return of 100 episodes after training. All agents use DreamerV3's 200M configuration (\cref{app:hyperparameters}). We aggregate human-normalized scores over games and seeds as on CARLA \citep{agarwal_deep_2021}.

\begin{figure}[b]
  \centering
  \includegraphics[width=\linewidth]{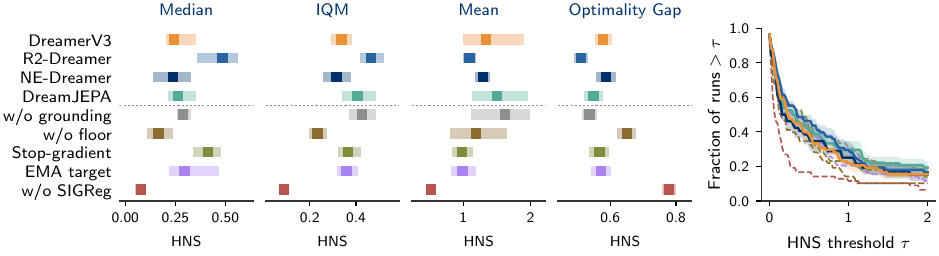}
  \caption{Human-normalized scores on the 26 Atari 100k games for the four agents (top) and five ablations of DreamJEPA (bottom), three seeds per game (NE-Dreamer: two), with 95\% stratified bootstrap intervals (left), and the fraction of runs above each score (right, ablations dashed).}
  \label{fig:atari}
\end{figure}

With the configuration it uses on CARLA, DreamJEPA is comparable to the other agents on Atari 100k (\cref{fig:atari}). Its interquartile mean is higher than those of DreamerV3 and NE-Dreamer and lower than R2-Dreamer's, with overlapping intervals. The probability of improvement does not differ from one half against DreamerV3 and NE-Dreamer and is below one half against R2-Dreamer (\cref{app:atari}). DreamJEPA has the highest mean score, and its lead over DreamerV3 comes mainly from Breakout, Gopher, and Kangaroo.

\paragraph{Cost.} In a timing benchmark on one \gls{gpu}, DreamJEPA has the fewest parameters and the shortest update of the four timed agents (\cref{fig:runtime-params}). The timed variant has no variance floor and a larger grounding head than our configuration.

\subsection{Ablations}
\label{sec:ablation}
Each ablation changes one part of the configuration in \cref{tab:configs} on all 26 Atari 100k games (\cref{fig:atari}, bottom). \Cref{app:ablation-more} gives the numbers and further ablations on two games and three CARLA tasks.

\paragraph{\Gls{sigreg} against an \gls{ema} target and a stop-gradient.} Without \gls{sigreg}, DreamJEPA scores below DreamerV3 on every aggregate, so the prediction objective alone does not train a competitive world model. An \gls{ema} target in place of \gls{sigreg}, and a stop-gradient on the target in addition to it, both lower the interquartile mean, and the configuration scores higher than either on more than half of the games and seed pairs. In our setting, \gls{sigreg} with gradients through the target is therefore the better way to prevent collapse.

\paragraph{The variance floor carries the CARLA configuration over to Atari.} Without the floor, the configuration selected on CARLA has the lowest interquartile mean of the variants with \gls{sigreg}, and on Breakout, its posterior entropy and return drop sharply (\cref{tab:ablation}). On CARLA, the interquartile mean success rate is higher with the floor at both observation levels, but the intervals overlap (\cref{fig:config-ablation}). The floor is therefore needed on Atari, and we detect no loss from it on CARLA.

\paragraph{Grounding does not improve the Atari aggregate.} Without grounding, the aggregate scores are about the same. Grounding matters on single tasks: without it, the posterior entropy on Breakout rises and the return falls, and with cameras, single seeds fail on the medium right turn (\cref{app:ablation-more}).

\section{Conclusion}
\label{sec:conclusion}

We compared pixel reconstruction with regularized embedding prediction as the training signal of a world model, with everything else shared. For this comparison, we introduced DreamJEPA, a Dreamer agent that predicts the next embedding instead of the pixels. On CARLA, reconstruction gives the higher success rate with a privileged map and DreamJEPA with cameras. We conjecture that reconstruction is the stronger learning signal when the observation contains little beyond what the task needs, as the privileged map does. Camera images under changing weather contain task-irrelevant detail, which the pixel loss requires the latent to encode. In our probes, the route can be read from DreamJEPA's camera latent but hardly from DreamerV3's, and DreamJEPA's encodes less of the weather. A decoder-free objective requires the latent to encode only what predicts the next embedding, and we hypothesize that this is why the switch to cameras reduces DreamJEPA's success rate less. Removing the decoder is not sufficient by itself: without a regularizer on the embedding statistics, Dreamer-CDP has the lowest camera score, and DreamJEPA without \gls{sigreg} scores below DreamerV3 on Atari. The regularizer thus takes over the role of the decoder in preventing an uninformative latent, without requiring the latent to encode every pixel. With the variance floor, the configuration selected on CARLA is also comparable to DreamerV3 and R2-Dreamer on Atari 100k, where the intervals overlap, and it has fewer parameters than DreamerV3.

\paragraph{Limitations.}
The results rest on three seeds per task and game, and on two for NE-Dreamer. We selected DreamJEPA's configuration on CARLA runs that also enter the comparison and, for the variance floor, on Breakout (\cref{app:atari}), but did not tune the baselines, which favours DreamJEPA. NE-Dreamer was not run on CARLA. The observation levels change the sensor, the route input, and the weather together, so the results do not isolate visual detail. The probes show what can be read from the latent states, not that the lost route causes DreamerV3's failure with cameras. A \gls{jepa} objective discards what is hard to predict, not what is irrelevant. The weather is constant within an episode and therefore predictable, so DreamJEPA's lower weather accuracy may stem from the 256-dimensional projection or from \gls{sigreg} instead of the prediction objective, which we did not test. The timing comes from one run per agent and a DreamJEPA variant. We do not test sparse rewards, under which self-predictive representations have been reported to trail observation prediction \citep{ni_bridging_2024}.

\paragraph{Acknowledgements.}
This research has been partly funded by the German Federal Ministry of Research, Technology and Space within the project ``H2Smart: Automatisierter Energietransport auf Binnenwasserstra\ss en -- am Beispiel Nord-Ostsee-Kanal'' (grant 03WIR7710A).

\bibliographystyle{unsrtnat}
\bibliography{references}

\IfFileExists{appendix.tex}{\clearpage\appendix\crefalias{section}{appendix}\crefalias{subsection}{subappendix}
\section{DreamJEPA details}
\label{app:method-details}

\paragraph{Architecture.}
The predictor $F$ has a linear layer of width 256, \gls{rms} normalization, \gls{silu}, and a linear output layer. The projector $P$ has a linear layer, batch normalization over the pooled batch, \gls{silu}, and a second linear layer with 256 outputs. The output layer has no normalization because the norm of an isotropic Gaussian sample varies. The encoder for CARLA O2 concatenates a 4608-dimensional camera encoder output with a 512-dimensional route and speed \gls{mlp} output. Both branches end in \gls{rms} normalization and \gls{silu}, which bounds each coordinate of $e_t$ below by approximately $-0.28$. The other observations use a convolutional encoder with the same final activation. The grounding head $G$ is a bias-free linear layer and reads the flattened posterior sample. Its mean squared error encourages linear recovery of the trainable embedding. The variance penalty acts on individual coordinates and allows correlations among them.

\subsection{World-model implementation}
\label{app:wm-implementation}
Each replay sequence has $T+1$ rows. The leading row supplies the stored latent state and the action into the first of the $T$ training steps. At an episode start, the recurrent update zeroes the previous state and incoming action. The one-step prediction loss includes these reset rows. For posterior and prior sampling, we mix the categorical probabilities with $1\%$ uniform probability. The \gls{kl} terms in \eqref{eq:dreamjepa-dynamics} use the probabilities before mixing and sum over latent variables before applying the one-nat lower bound. For \eqref{eq:var}, we compute $\sigma_d=\sqrt{\widehat{\operatorname{Var}}(e_{\cdot,d})+10^{-4}}$ in float32, using the sample variance with denominator $BT-1$ over the pooled batch.

\paragraph{SIGReg.}
We use LeWorldModel's statistic \citep{maes_leworldmodel_2026} with $M=1024$ directions drawn anew at each update. We approximate the integral in \eqref{eq:sigreg} over $[-3,3]$ by trapezoidal quadrature with 17 knots on $[0,3]$ and symmetry about zero. We pool all $BT=1024$ projections for each direction, including correlated samples from the same sequence. LeWorldModel tests each time step separately\footnote{\url{https://github.com/lucas-maes/le-wm/blob/8edfeb3/module.py}}, which would give $B=16$ samples per test in our setting.

\paragraph{Configurations.}
\Cref{tab:configs} lists the DreamJEPA loss configuration, which is the same on both benchmarks, and the widths it acts on, which follow the DreamerV3 configuration of each benchmark. The shared loss settings are defined in the training code's \texttt{unified/dreamjepa\_losses.yaml}. The corresponding Hydra experiments are \texttt{dreamer/unified/atari100k}, \texttt{dreamer/unified/carla\_o0}, and \texttt{dreamer/unified/carla\_o2}. The code will be released.

\begin{table}[h]
  \centering
  \caption{DreamJEPA configuration, the same on Atari 100k and CARLA (top), and the widths it acts on (bottom). sg: stop-gradient on the prediction target. $e_t$: encoder output (CARLA: O0\,/\,O2), $h_t$: recurrent state, $z_t$: categorical latent (variables $\times$ classes).}
  \label{tab:configs}
  \small
  \begin{tabular}{@{}cccccccc@{}}
    \toprule
    Predictor input & sg & $\beta_{\text{jepa}}$ & $\beta_{\text{sig}}$ & $\beta_{\text{g}}$ & Grounding input & $\beta_{\text{var}}$ & $\gamma_{\text{var}}$ \\
    \midrule
    $h_t$ & no & 40 & 1 & 10 & $z_t$ & 25 & 0.1 \\
    \bottomrule
  \end{tabular}

  \medskip
  \begin{tabular}{@{}lcccc@{}}
    \toprule
    Benchmark & $e_t$ & $h_t$ & $z_t$ & $p_t$ \\
    \midrule
    CARLA & 8192\,/\,5120 & 512 & $32\times32$ & 256 \\
    Atari 100k & 4096 & 8192 & $32\times64$ & 256 \\
    \bottomrule
  \end{tabular}
\end{table}

\paragraph{Optional terms.}
Two further terms are implemented and disabled in the shared configuration (\cref{sec:ablation}). Temporal straightening \citep{wang_temporal_2026} penalizes the curvature of a latent trajectory $y_t$ with $1-\cos(v_t,v_{t+1})$, where $v_t=y_{t+1}-y_t$. In the ablations, we apply it to the projections $p_t$, the predictions $F(h_t)$, or the recurrent states $h_t$. Multi-step prediction rolls the prior open-loop for $k=2,\dots,K$ steps with the recorded actions and adds the error of predicting $p_{t+k}$ with weight $0.5^{k-1}$, as in TD-MPC2 \citep{hansen_td-mpc2_2024}.

\subsection{Actor--critic implementation}
\label{app:actor-critic-details}
In imagination, $\hat c_t$ is the Bernoulli mean. The scalar reward and value readouts are probability-weighted averages of the two-hot bin values, followed by an inverse symlog transform when the bins are in symlog space. We use $H=15$, $\gamma=1-1/333$, and $\lambda=0.95$. Let $w_t=\prod_{i=0}^{t}(\gamma\hat c_i)$, including the continuation at the initial posterior state, and $A_t=(R_t^\lambda-v_\psi(s_t))/\max(1,S)$, where $S$ is the difference of the moving averages of the 95th and 5th percentiles of the imagined returns, each with decay $0.99$. With $\langle\cdot\rangle_{\mathrm{imag}}$ denoting a mean over posterior starts and $t=0,\ldots,H-1$, the imagined losses are
\begin{equation}
  \begin{aligned}
    \mathcal{L}_{\pi}
      &= -\bigl\langle \mathrm{sg}(w_t)\bigl(\mathrm{sg}(A_t)\ln\pi_\theta(a_t\mid s_t)
         +\eta\,\mathrm{H}[\pi_\theta(\cdot\mid s_t)]\bigr)\bigr\rangle_{\mathrm{imag}},\\
    \mathcal{L}_{v}
      &= \bigl\langle \mathrm{sg}(w_t)\bigl(\ell_v(\mathrm{sg}(R^\lambda_t),s_t)
        + \ell_v(\mathrm{sg}(v'(s_t)),s_t)\bigr)\bigr\rangle_{\mathrm{imag}}.
  \end{aligned}
  \label{eq:imagined-losses}
\end{equation}
Here $\ell_v(y,s)$ is the critic's two-hot cross-entropy for scalar target $y$ at state $s$, and $v'$ is the scalar readout of the slow critic. We apply a stop-gradient to the imagined actions in the actor loss and to the imagined states in both losses.

On replay, let $u_t$ indicate the last row of an episode, including truncations, and let $b_t$ be the first imagined return from the replay state at step $t$. The replay target $Y_t$ uses the observed reward, $c_{t+1}=1-\mathrm{is\_terminal}_{t+1}$, and the bootstrap $b_{t+1}$.
\begin{equation}
  Y_t=r_{t+1}+\gamma c_{t+1}\Bigl(\bigl(1-\lambda(1-u_{t+1})\bigr)b_{t+1}
        +\lambda(1-u_{t+1})Y_{t+1}\Bigr),\qquad Y_T=b_T .
  \label{eq:replay-target}
\end{equation}
The replay loss averages $(1-u_t)\bigl[\ell_v(\mathrm{sg}(Y_t),s_t)+\ell_v(\mathrm{sg}(v'(s_t)),s_t)\bigr]$ over the $B$ sequences and $t=1,\ldots,T-1$. The replay features carry gradients into the world model. This loss has weight $0.3$ on Atari and $0$ on CARLA.

\paragraph{Training loop.}
\Cref{alg:dreamjepa} summarizes the update. CARLA starts with 1024 random-action steps. Atari samples from the initialized policy from the first step. Once replay is ready and any prefill is complete, we update every $BT/\rho$ environment steps, with $B=16$, $T=64$, and replay ratio $\rho=128$ on Atari and $512$ on CARLA. The slow critic uses an \gls{ema} update with $\tau=0.02$ before computing each batch loss. All losses share one optimizer.

\begin{algorithm}[H]
  \caption{DreamJEPA training.}
  \label{alg:dreamjepa}
  \begin{algorithmic}[1]
    \Require Replay ratio $\rho$, batch shape $B\times T$, imagination horizon $H$, and loss weights $\beta$
    \State Initialize the world model $(E, f, q, p, P, F, G)$ with reward and continue heads, the actor $\pi$, the critic $v$, and the slow critic $v'\gets v$
    \State Initialize the replay buffer $\mathcal{D}$
    \While{the environment step budget is not used up}
      \State Update the posterior $s_t$ from $o_t$ and the previous state and action, resetting at episode starts
      \State Sample $a_t \sim \pi(\cdot\mid s_t)$ or use a random action during prefill
      \State Execute $a_t$ and store the transition and posterior state in $\mathcal{D}$
      \If{replay is ready and an update is due}
        \State Update the slow critic $v' \gets (1-\tau)v' + \tau v$
        \State Sample $B$ windows of $T+1$ rows from $\mathcal{D}$
        \State Read $(h_0,z_0)$ from the first row and align each training step with its incoming action $a_{t-1}$
        \State \textit{World-model learning}
        \State $e_t \gets E(o_t)$ and $p_t \gets P(e_t)$ for $t = 1, \dots, T$
        \For{$t = 1, \dots, T$} \Comment{reset at episode starts}
          \State $h_t \gets f(h_{t-1}, z_{t-1}, a_{t-1})$, \ $z_t \sim q(z_t \mid h_t, e_t)$ with straight-through gradients
        \EndFor
        \State Compute $\mathcal{L}^{\text{pred}}_t$, $\mathcal{L}^{\text{dyn}}_t$, and $\mathcal{L}^{\text{rep}}_t$ with \eqref{eq:dreamjepa-dynamics}
        \State $\mathcal{L}^{\text{jepa}}_t \gets \tfrac{1}{D_p}\lVert F(h_t) - p_t \rVert_2^2$ \Comment{DreamJEPA}
        \State Draw $M$ unit directions $u_k$ and compute $\mathcal{R}_{\text{SIGReg}}(\{p_t\}_{B\times T})$ \Comment{DreamJEPA}
        \State $\mathcal{L}^{\text{g}}_t \gets \tfrac{1}{D}\lVert G(z_t) - \mathrm{sg}(e_t) \rVert_2^2$ \Comment{DreamJEPA}
        \State Compute $\mathcal{R}_{\text{var}}(\{e_t\}_{B\times T})$ \eqref{eq:var} \Comment{DreamJEPA}
        \State $\mathcal{L}_{\text{WM}} \gets$ \eqref{eq:dreamjepa}
        \State \textit{Actor--critic learning}
        \State From each posterior state $\mathrm{sg}(s_t)$, imagine $H$ transitions with the prior and actions from $\pi$
        \State Read $\hat r$ and $\hat c$, compute $R^\lambda$ with \eqref{eq:lambda-return}, and update the return scale
        \State Compute the weighted actor and critic losses $\mathcal{L}_\pi$ and $\mathcal{L}_v$ with \eqref{eq:imagined-losses}
        \State Compute the replay critic loss $\mathcal{L}_{\text{replay}}$ with targets from \eqref{eq:replay-target}
        \State Take one gradient step on $\mathcal{L}_{\text{WM}} + \mathcal{L}_{\pi} + \mathcal{L}_{v} + \beta_{\text{replay}} \mathcal{L}_{\text{replay}}$
        \State Store the computed posterior states $(h_t,z_t)$ at the corresponding replay rows
      \EndIf
    \EndWhile
  \end{algorithmic}
\end{algorithm}

\section{Hyperparameters and Compute}
\label{app:hyperparameters}

\paragraph{Reproducing the CarDreamer baseline.}
CarDreamer \citep{gao_cardreamer_2025} builds on the 2023 DreamerV3 code and hyperparameters, which differ from the 2024 version \citep{hafner_mastering_2025} that our Atari agents use in the encoder, the loss scales, the optimizer, and the return representation (\cref{tab:hyperparameters}). On the hard right turn with O0 and three seeds, our implementation with the 2023 settings reaches $95.8\%$ success, against $92.4\%$ for the CarDreamer code and $99.6\%$ reported by \citet{gao_cardreamer_2025}, and it needs $6.0$\,h of wall-clock time against $7.4$\,h for the CarDreamer code (\cref{fig:carla-baseline}). With the 2024 settings it does not solve the task ($0\%$ success, $16.5\%$ collisions, and a mean speed of $0.62$\,m/s, \cref{fig:carla-baseline}). \Cref{fig:carla-ablation} sets one group of components at a time back to 2023. The symlog two-hot return representation ($+43$ training return) and the 2023 loss scales ($+39$) give the two largest gains, while the optimizer, the architecture, and the replay buffer change the return by less than $2$. Only the complete 2023 configuration reaches the reference return of $297$, against $175$ with the 2024 settings. In the two strongest partial mixes, one of three runs came close to the reference and the other two did not, so every CARLA agent uses the complete 2023 configuration.

\begin{figure}[h]
  \centering
  \includegraphics[width=\linewidth]{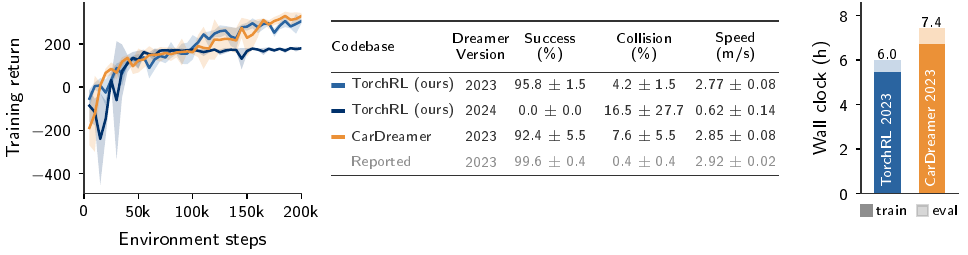}
  \caption{Our DreamerV3 with the 2023 and 2024 settings, the CarDreamer code, and the results reported by \citet{gao_cardreamer_2025} on the hard right turn with O0, with three seeds for our runs and the CarDreamer code. Left: training return. Middle: evaluation success, collision rate, and speed. Right: wall-clock time.}
  \label{fig:carla-baseline}
\end{figure}

\begin{figure}[h]
  \centering
  \includegraphics[width=\linewidth]{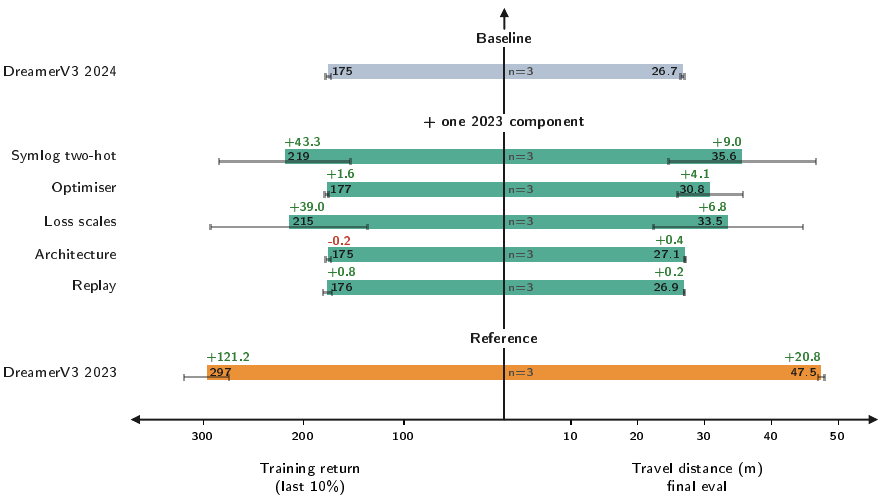}
  \caption{DreamerV3 with the 2024 settings and one group of components set back to 2023, on the hard right turn with O0, three runs each. Two of the three symlog two-hot runs share seed 1. All three trained to the end, so this group covers two seeds instead of three. Left: training return over the last $10\%$ of training. Right: travel distance in the final evaluation. The numbers above the bars are differences from the 2024 settings.}
  \label{fig:carla-ablation}
\end{figure}

\paragraph{Hyperparameters.}
\Cref{tab:hyperparameters} lists the settings that all agents of a benchmark share and the terms that distinguish their objectives. On Atari 100k, we use the 2024 settings of DreamerV3 with its 200M configuration, and on CARLA the 2023 settings and the small configuration of CarDreamer. All agents train with one LaProp optimizer and three seeds per task or game (NE-Dreamer: two), and they are evaluated after training as described in \cref{sec:setup}. On Atari, the shared modules have $145.7$M parameters on Breakout, to which the decoder of DreamerV3 adds $20.3$M, the projection of R2-Dreamer $41.9$M, and the predictor, projector, and grounding head of DreamJEPA $2.2$M, $1.1$M, and $8.4$M.

\begin{table}[h]
  \centering
  \caption{Hyperparameters per benchmark (top) and the terms that distinguish the objectives (bottom). Replay ratio: replayed steps per environment step. $\beta$: loss weights as in \eqref{eq:dreamjepa}.}
  \label{tab:hyperparameters}
  \small
  \begin{tabular}{@{}lll@{}}
    \toprule
    & Atari 100k & CARLA \\
    \midrule
    Environment steps, action repeat & 100k, 4 & 200k, 1 (10\,Hz) \\
    Recurrent state $h_t$, MLP width, CNN depth & 8192, 1024, 64 & 512, 512, 32 \\
    Categorical latent $z_t$ & $32\times64$ & $32\times32$ \\
    Batch $B\times T$, replay ratio & $16\times64$, 128 & $16\times64$, 512 \\
    Replay capacity, random prefill & 100k, 0 & 200k, 1024 \\
    Learning rate (world model\,/\,actor--critic) & $4\cdot10^{-5}$\,/\,$4\cdot10^{-5}$ & $10^{-4}$\,/\,$3\cdot10^{-5}$ \\
    LaProp $\epsilon$, gradient clipping & $10^{-20}$, adaptive at 0.3 & $10^{-8}$, none \\
    Warm-up steps, precision & 1000, bf16 & 0, fp16 \\
    Reward and critic two-hot & raw (2024) & symlog (2023) \\
    $\beta_{\text{dyn}}$, $\beta_{\text{rep}}$, replayed critic & 1, 0.1, 0.3 & 0.5, 0.1, 0 \\
    Imagination $H$, $\gamma$, $\lambda$, entropy & 15, $1-1/333$, 0.95, $3\cdot10^{-4}$ & 15, $1-1/333$, 0.95, $3\cdot10^{-4}$ \\
    \midrule
    DreamerV3 & \multicolumn{2}{l}{reconstruction weight 1} \\
    R2-Dreamer & \multicolumn{2}{l}{Barlow Twins weight 0.05, off-diagonal weight $5\cdot10^{-4}$} \\
    NE-Dreamer (Atari only) & \multicolumn{2}{l}{Barlow Twins weight 1, off-diagonal weight $5\cdot10^{-4}$, 2-layer causal transformer} \\
    Dreamer-CDP (CARLA only) & \multicolumn{2}{l}{prediction weight 500, encoder learning rate $6\cdot10^{-6}$, dynamics $4\cdot10^{-4}$} \\
    DreamJEPA & \multicolumn{2}{l}{\cref{tab:configs}} \\
    \bottomrule
  \end{tabular}
\end{table}

\paragraph{Compute.}
Each run uses one \gls{gpu}. The runs were spread over NVIDIA B200, RTX PRO 6000 Blackwell, RTX 5090, RTX 4090, RTX 3090, RTX 6000 Ada, A100, and RTX 2080 Ti \glspl{gpu}, so the wall-clock times in \cref{tab:compute} are not a controlled comparison of the agents. \Cref{fig:runtime-params} gives a controlled comparison instead: one run of 30k environment steps, about 3,750 updates, per agent on Breakout on one RTX 5090, with a warm compilation cache, timed by the median time per update. A full run on Atari 100k has about 12.5k updates. No timing run uses the DreamJEPA configuration of \cref{tab:configs}. The timed run predicts from $h_t$ as well, but grounds from $[h_t, z_t]$ with a $41.9$M head instead of from $z_t$ with an $8.4$M head, stops the gradient at the target, and has no variance floor. The parameter counts in \cref{fig:runtime-params} are those of the configuration of \cref{tab:configs}. On CARLA, the times include the simulator, which runs on the same machine, and the final evaluation of 50k steps. The runs of the main comparison took $2{,}434$ \gls{gpu} hours on CARLA and $447$ on Atari 100k (\cref{tab:compute}), without the ablations, the probes, and the runs during development. In \cref{fig:runtime-params}, R2-Dreamer and Dreamer-CDP add more parameters than DreamerV3's decoder but still update faster, which indicates that the decoder costs time mainly by reconstructing the images, not by its size.

\begin{figure}[h]
  \centering
  \includegraphics[width=\linewidth]{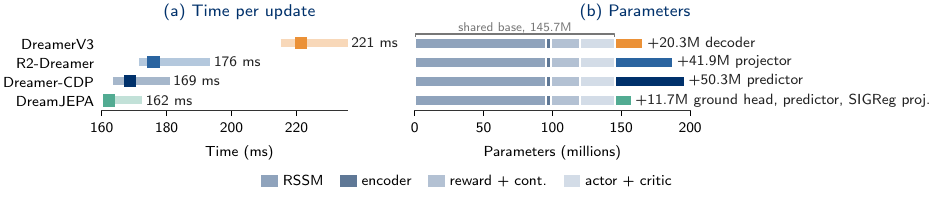}
  \caption{Cost on Breakout on one RTX 5090. (a) Median time per update over a benchmark run of 30k environment steps, with the range as a bar. (b) Parameters, split into the modules that all agents share and those that each objective adds. The timed DreamJEPA run grounds from $[h_t, z_t]$ instead of $z_t$ and has no variance floor.}
  \label{fig:runtime-params}
\end{figure}

\begin{table}[h]
  \centering
  \caption{Training runs behind \cref{fig:carla-suite,fig:atari}, median wall-clock hours per run, and the total, which equals GPU hours because each run uses one GPU.}
  \label{tab:compute}
  \small
  
\begin{tabular}{llrrr}
\toprule
Benchmark & Agent & Runs & Median hours per run & GPU hours \\
\midrule
CARLA O0 & DreamerV3 & 45 & 5.7 & 262 \\
CARLA O0 & R2-Dreamer & 45 & 7.7 & 345 \\
CARLA O0 & Dreamer-CDP & 45 & 5.6 & 259 \\
CARLA O0 & DreamJEPA & 45 & 5.2 & 262 \\
CARLA O2 & DreamerV3 & 45 & 8.7 & 367 \\
CARLA O2 & R2-Dreamer & 45 & 7.9 & 346 \\
CARLA O2 & Dreamer-CDP & 45 & 5.7 & 278 \\
CARLA O2 & DreamJEPA & 45 & 7.2 & 315 \\
Atari 100k & DreamerV3 & 78 & 1.2 & 106 \\
Atari 100k & R2-Dreamer & 78 & 1.2 & 106 \\
Atari 100k & NE-Dreamer & 52 & 1.4 & 83 \\
Atari 100k & DreamJEPA & 78 & 1.6 & 152 \\
\bottomrule
\end{tabular}

\end{table}

\section{Atari 100k per game}
\label{app:atari}

\Cref{tab:atari-games} gives the final score of every agent on each of the 26 games, and \cref{fig:atari-games} the human-normalized scores per game together with the aggregates of DreamJEPA without the variance floor (the configuration selected on CARLA, \cref{sec:ablation}). Every score is the mean over three seeds, or two for NE-Dreamer, of the mean return of 100 episodes after training. Over the 26 games, DreamJEPA's interquartile mean human-normalized score is $0.41$ ($[0.34, 0.49]$), against $0.34$ ($[0.29, 0.38]$) for DreamerV3, $0.47$ ($[0.42, 0.52]$) for R2-Dreamer, and $0.32$ ($[0.26, 0.38]$) for NE-Dreamer (\cref{fig:atari}). The probability that DreamJEPA scores higher on a randomly drawn game and pair of seeds is $0.45$ ($[0.36, 0.53]$) against DreamerV3, $0.40$ ($[0.33, 0.47]$) against R2-Dreamer, and $0.56$ ($[0.47, 0.65]$) against NE-Dreamer. R2-Dreamer has the highest median ($0.49$, against $0.26$ for DreamJEPA and $0.24$ for both DreamerV3 and NE-Dreamer), and DreamJEPA the highest mean ($1.50$, against $1.34$ for DreamerV3, $1.29$ for NE-Dreamer, and $1.10$ for R2-Dreamer). NE-Dreamer is the method closest to DreamJEPA. It has a lower interquartile mean, but with two seeds the comparison does not separate the two. The variance floor was selected on Breakout. On the other 25 games, DreamJEPA's interquartile mean human-normalized score is $0.36$, close to DreamerV3's $0.35$, and $0.25$ without the floor.

\begin{table}[h]
  \centering
  \caption{Final score per Atari 100k game, mean over three seeds (NE-Dreamer: two), with the random and human reference scores used for normalization \citep{aitchison_atari-5_2023}. w/o floor: DreamJEPA without the variance floor. Last row: interquartile mean human-normalized score over games and seeds.}
  \label{tab:atari-games}
  \small
  
\begin{tabular}{lrrrrrrr}
\toprule
Game & Random & Human & DreamerV3 & R2-Dreamer & NE-Dreamer & DreamJEPA & w/o floor \\
\midrule
Alien & 227.8 & 7127.7 & 816.3 & 1310.0 & 1198.5 & 633.2 & 394.8 \\
Amidar & 5.8 & 1719.5 & 113.5 & 123.3 & 95.6 & 112.9 & 54.4 \\
Assault & 222.4 & 742.0 & 682.7 & 733.5 & 734.9 & 597.8 & 623.9 \\
Asterix & 210.0 & 8503.3 & 992.5 & 1249.8 & 872.2 & 1095.5 & 1167.5 \\
BankHeist & 14.2 & 753.1 & 77.6 & 40.8 & 19.7 & 112.4 & 128.7 \\
BattleZone & 2360.0 & 37187.5 & 15836.7 & 17876.7 & 12425.0 & 14626.7 & 11270.0 \\
Boxing & 0.1 & 12.1 & 91.9 & 79.2 & 70.9 & 90.2 & 90.1 \\
Breakout & 1.7 & 30.5 & 7.7 & 18.1 & 5.1 & 91.3 & 3.8 \\
ChopperCommand & 811.0 & 7387.8 & 1369.7 & 2312.7 & 2065.0 & 1872.7 & 1531.3 \\
CrazyClimber & 10780.5 & 35829.4 & 79766.7 & 69477.3 & 60586.5 & 69552.3 & 28967.3 \\
DemonAttack & 152.1 & 1971.0 & 319.4 & 327.1 & 276.5 & 280.4 & 307.3 \\
Freeway & 0.0 & 29.6 & 0.0 & 0.0 & 0.0 & 0.0 & 0.0 \\
Frostbite & 65.2 & 4334.7 & 954.3 & 3129.7 & 1639.9 & 758.2 & 1915.0 \\
Gopher & 257.6 & 2412.5 & 2538.7 & 1388.8 & 1393.1 & 7543.5 & 445.4 \\
Hero & 1027.0 & 30826.4 & 9335.7 & 5627.4 & 3354.9 & 4324.4 & 6294.0 \\
Jamesbond & 29.0 & 302.8 & 243.7 & 445.5 & 677.5 & 199.2 & 246.0 \\
Kangaroo & 52.0 & 3035.0 & 1556.0 & 8585.7 & 1764.5 & 5326.0 & 1248.0 \\
Krull & 1598.0 & 2665.5 & 9534.0 & 8163.9 & 3741.2 & 9036.6 & 8384.9 \\
KungFuMaster & 258.5 & 22736.3 & 22323.0 & 22818.0 & 11557.5 & 18745.7 & 22169.3 \\
MsPacman & 307.3 & 6951.6 & 1477.4 & 1414.1 & 1227.0 & 1484.9 & 1022.1 \\
Pong & -20.7 & 14.6 & -3.4 & 18.8 & 14.6 & 20.3 & -7.3 \\
PrivateEye & 24.9 & 69571.3 & 1362.7 & 100.0 & 129.2 & 1745.3 & 100.0 \\
Qbert & 163.9 & 13455.0 & 1495.6 & 1468.9 & 1390.2 & 956.3 & 599.7 \\
RoadRunner & 11.5 & 7845.0 & 11960.0 & 12273.3 & 7807.0 & 7416.3 & 4176.0 \\
Seaquest & 68.4 & 42054.7 & 629.6 & 1194.1 & 613.9 & 551.1 & 537.9 \\
UpNDown & 533.4 & 11693.2 & 98871.3 & 11301.7 & 169309.1 & 91566.9 & 122509.8 \\
IQM (HNS) & 0.00 & 1.00 & 0.34 & 0.47 & 0.32 & 0.41 & 0.23 \\
\bottomrule
\end{tabular}

\end{table}

\begin{figure}[h]
  \centering
  \includegraphics[width=\linewidth]{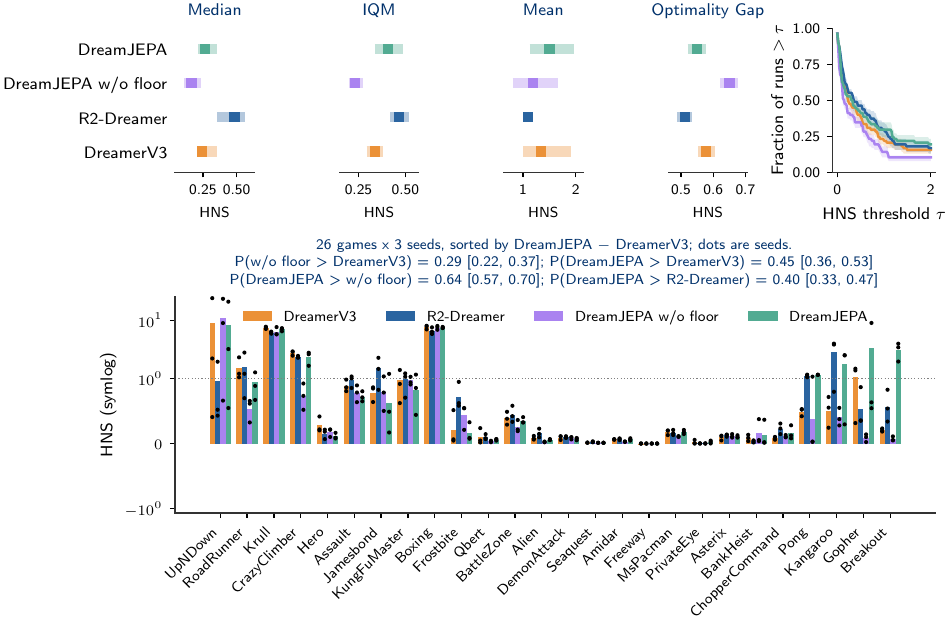}
  \caption{Atari 100k, 26 games, three seeds: our DreamerV3, R2-Dreamer, DreamJEPA without the variance floor (w/o floor), and DreamJEPA. Top: aggregates of the human-normalized score with 95\% stratified bootstrap intervals, and the performance profile. Bottom: mean human-normalized score per game, sorted by the difference between DreamJEPA and DreamerV3, with the seeds as dots.}
  \label{fig:atari-games}
\end{figure}

\section{Variance floor on CARLA}
\label{app:config-ablation}

\Cref{fig:config-ablation} adds DreamJEPA without the variance floor to \cref{fig:carla-suite}. The floor raises the interquartile mean success rate from $71.8\%$ to $77.3\%$ with maps and from $67.4\%$ to $68.7\%$ with cameras. The intervals overlap, so three seeds do not show whether the gain with maps is systematic.

\begin{figure}[h]
  \centering
  \includegraphics[width=\linewidth]{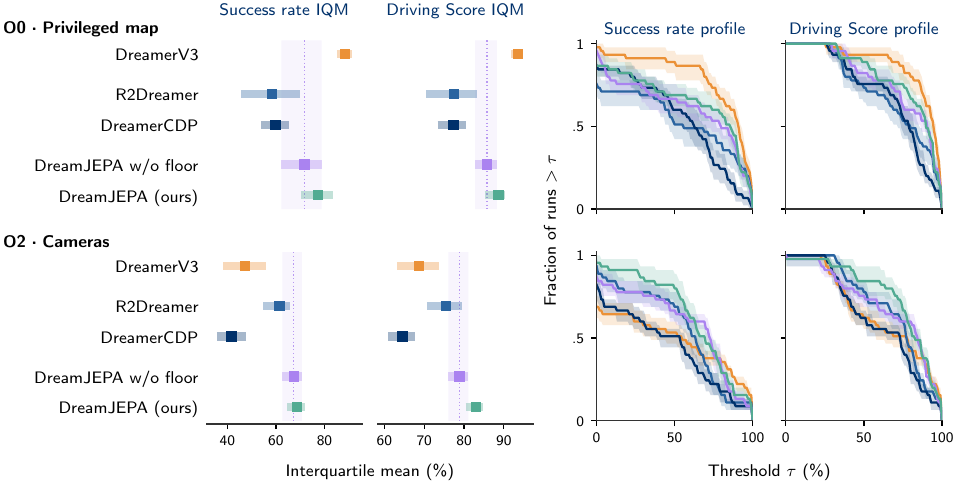}
  \caption{Interquartile mean and performance profiles of the success rate and driving score as in \cref{fig:carla-suite}, with DreamJEPA without the variance floor (w/o floor, band and dotted line) as a fifth agent, three seeds per task.}
  \label{fig:config-ablation}
\end{figure}

\Cref{tab:var-floor} shows what the floor does to the encoder output. With the floor, the hinge of \eqref{eq:var} is almost zero at the end of training on both benchmarks, and the spread of $e_t$ is larger than without it, by about a factor of two on Atari.

\begin{table}[h]
  \centering
  \caption{The encoder output $e_t$ of DreamJEPA with and without the variance floor at the end of training, mean over the runs of \cref{fig:carla-suite,fig:config-ablation,fig:atari-games}. Mean std: standard deviation of each dimension over the $B\times T$ batch, averaged over the dimensions. Shortfall: $\mathcal{R}_{\text{var}}$ of \eqref{eq:var} with $\gamma_{\text{var}}=0.1$, logged only with the floor.}
  \label{tab:var-floor}
  \small
  
\begin{tabular}{llrcc}
\toprule
Benchmark & Floor & Runs & Mean std of $e_t$ & Shortfall below $\gamma$ \\
\midrule
Atari 100k & no & 78 & $0.219$ & -- \\
Atari 100k & yes & 78 & $0.427$ & $4.5\times10^{-5}$ \\
CARLA O0 & no & 45 & $0.249$ & -- \\
CARLA O0 & yes & 45 & $0.273$ & $4.9\times10^{-5}$ \\
CARLA O2 & no & 45 & $0.210$ & -- \\
CARLA O2 & yes & 45 & $0.255$ & $1.3\times10^{-4}$ \\
\bottomrule
\end{tabular}

\end{table}

\section{SIGReg sensitivity and embedding width}
\label{app:sigreg-width}

For a direction $u$ drawn uniformly from the unit sphere in $\mathbb{R}^D$, the projected variance $u^\top\Sigma u$ has mean $\operatorname{tr}(\Sigma)/D$ whatever the shape of $\Sigma$. Anisotropy shows in its spread across directions,
\begin{equation}
  \operatorname{Var}_u\bigl(u^\top\Sigma u\bigr) = \frac{2}{D(D+2)}\sum_{i}\bigl(\lambda_i-\bar\lambda\bigr)^2 .
\end{equation}
If a fixed fraction $r$ of the eigenvalues is equal and the rest are zero, the standard deviation of $u^\top\Sigma u$ relative to its mean is $\sqrt{2(1-r)/(r(D+2))}$, which decays as $D^{-1/2}$. For high-dimensional point clouds whose scaled norms concentrate and whose points are nearly orthogonal, most one-dimensional projections are close to Gaussian whatever the distribution \citep{diaconis_asymptotics_1984}. \Cref{tab:sigreg-width} measures the effect at the training batch shape, for the pooled test that DreamJEPA uses and for LeWorldModel's test per time step (\cref{app:wm-implementation}). In the pooled test, removing two thirds of the directions raises the \gls{sigreg} value far more at $D=256$, the width of the projection that DreamJEPA regularizes, than at the Atari encoder width of $4096$. The mean difference exceeds twice the standard deviation of the paired differences at every width in the table. In the test per time step, which has 16 samples, it does so only up to $D=256$. Pooling the batch and projecting to 256 dimensions therefore both make the collapse easier to detect in this synthetic test. The criterion is not a general threshold.

\begin{table}[h]
  \centering
  \caption{\Gls{sigreg} value of an isotropic Gaussian and of one with two thirds of its directions removed and the same total variance, at the training batch shape ($T=64$, $B=16$), mean $\pm$ standard deviation over 32 repetitions. Left: one test over all 1024 samples, as in DreamJEPA. Right: one test per time step, averaged over the 64 steps. Difference: paired over repetitions that share the random draws. Detectable: the mean difference exceeds twice its standard deviation.}
  \label{tab:sigreg-width}
  \footnotesize
  \setlength{\tabcolsep}{4pt}
  
\begin{tabular}{rcccccc}
\toprule
 & \multicolumn{4}{c}{Pooled, 1024 samples (DreamJEPA)} & \multicolumn{2}{c}{Per time step, 16 samples} \\ \cmidrule(lr){2-5}\cmidrule(lr){6-7}
$D$ & Isotropic & Two thirds removed & Difference & Detectable & Difference & Detectable \\
\midrule
192 & $1.062 \pm 0.070$ & $3.648 \pm 0.154$ & $+2.586 \pm 0.148$ & yes & $+0.0350 \pm 0.0132$ & yes \\
256 & $1.055 \pm 0.052$ & $3.009 \pm 0.115$ & $+1.954 \pm 0.119$ & yes & $+0.0302 \pm 0.0083$ & yes \\
1024 & $1.053 \pm 0.039$ & $1.544 \pm 0.055$ & $+0.491 \pm 0.070$ & yes & $+0.0065 \pm 0.0059$ & no \\
2048 & $1.042 \pm 0.035$ & $1.288 \pm 0.045$ & $+0.245 \pm 0.044$ & yes & $+0.0036 \pm 0.0057$ & no \\
4096 & $1.047 \pm 0.031$ & $1.173 \pm 0.038$ & $+0.127 \pm 0.050$ & yes & $+0.0015 \pm 0.0043$ & no \\
\bottomrule
\end{tabular}

\end{table}

\section{Ablations on more games and tasks}
\label{app:ablation-more}

\Cref{tab:ablation} changes one part of the configuration in \cref{tab:configs} at a time on Breakout and James Bond, and on the multi-route lane merge at both observation levels, with three seeds each. Its Atari IQM column repeats the interquartile means of \cref{fig:atari} over the 26 games.

\paragraph{All 26 Atari games.} Without \gls{sigreg}, the interquartile mean human-normalized score falls from $0.41$ to $0.09$ (\cref{fig:atari}), and the configuration scores higher on a game and pair of seeds with probability $0.82$ ($[0.76, 0.88]$). An \gls{ema} target in place of \gls{sigreg} and a stop-gradient on the target in addition to \gls{sigreg} both reach $0.36$, with probabilities of improvement of $0.60$ ($[0.52, 0.68]$) and $0.62$ ($[0.53, 0.70]$). Without the variance floor, the interquartile mean is $0.23$, and the probability of improvement $0.64$ ($[0.57, 0.70]$). Without grounding, the interquartile mean is $0.43$, and the probability of improvement $0.53$ ($[0.44, 0.61]$). On Breakout, the posterior entropy is $19$ nats with the configuration, $3$ without the floor, and $49$ without grounding.

\begin{table}[h]
  \centering
  \caption{Ablations of the configuration in \cref{tab:configs}, one change per row, mean $\pm$ standard deviation over three seeds. Breakout and James Bond: return over 100 episodes. Atari IQM: interquartile mean human-normalized score over the 26 games. Entropy: posterior entropy on Breakout in nats (at most $133$). LM: success rate on the multi-route lane merge with maps (O0) and cameras (O2). Defaults in parentheses. --: not run.}
  \label{tab:ablation}
  \footnotesize
  \setlength{\tabcolsep}{4pt}
  
\begin{tabular}{lcccccc}
\toprule
Variant & Breakout & Entropy & James Bond & Atari IQM & LM O0 (\%) & LM O2 (\%) \\
\midrule
DreamJEPA (\cref{tab:configs}) & $91.3 \pm 29.8$ & $19 \pm 3$ & $199 \pm 145$ & $0.41$ & $90.6 \pm 5.5$ & $57.8 \pm 4.7$ \\
\midrule
\emph{Collapse prevention} &  &  &  &  &  &  \\
No \gls{sigreg} ($\beta_{\text{sig}}=0$) & $4.3 \pm 1.5$ & $24 \pm 8$ & $86 \pm 15$ & $0.09$ & -- & -- \\
\gls{ema} target, no \gls{sigreg} & $26.2 \pm 9.3$ & $19 \pm 2$ & $271 \pm 94$ & $0.36$ & -- & -- \\
Stop-gradient on $p_t$ & $71.6 \pm 51.7$ & $16 \pm 3$ & $316 \pm 214$ & $0.36$ & -- & -- \\
Stop-gradient, no \gls{sigreg} & $11.0 \pm 2.7$ & $21 \pm 2$ & $288 \pm 66$ & -- & -- & -- \\
\midrule
\emph{\gls{sigreg} weight $\beta_{\text{sig}}$ (1)} &  &  &  &  &  &  \\
$0.1$ & $5.5 \pm 1.3$ & $12 \pm 1$ & $47 \pm 25$ & -- & -- & -- \\
$0.3$ & $10.1 \pm 2.0$ & $17 \pm 4$ & $154 \pm 55$ & -- & $94.2 \pm 2.6$ & $49.9 \pm 2.6$ \\
$3$ & $75.7 \pm 51.9$ & $20 \pm 2$ & $514 \pm 311$ & -- & $91.3 \pm 3.4$ & $52.4 \pm 13.2$ \\
\midrule
\emph{Prediction weight $\beta_{\text{jepa}}$ (40)} &  &  &  &  &  &  \\
$10$ & $48.0 \pm 37.1$ & $20 \pm 1$ & $269 \pm 65$ & -- & -- & -- \\
$20$ & $63.9 \pm 65.3$ & $20 \pm 1$ & $174 \pm 36$ & -- & -- & -- \\
$80$ & $49.6 \pm 45.8$ & $23 \pm 2$ & $227 \pm 86$ & -- & -- & -- \\
\midrule
\emph{Grounding} &  &  &  &  &  &  \\
No grounding ($\beta_{\text{ground}}=0$) & $55.3 \pm 13.6$ & $49 \pm 3$ & $310 \pm 54$ & $0.43$ & $86.6 \pm 8.9$ & $58.1 \pm 3.2$ \\
Ground from $[h_t, z_t]$ & $38.5 \pm 11.7$ & $51 \pm 7$ & $215 \pm 46$ & -- & -- & -- \\
\midrule
\emph{Variance floor $\gamma_{\text{var}}$ (0.1)} &  &  &  &  &  &  \\
$0.05$ & $15.8 \pm 9.6$ & $23 \pm 1$ & $333 \pm 76$ & -- & -- & -- \\
$0.3$ & $85.0 \pm 20.3$ & $21 \pm 1$ & $247 \pm 104$ & -- & -- & -- \\
No floor ($\beta_{\text{var}}=0$) & $3.8 \pm 1.0$ & $3 \pm 0$ & $246 \pm 81$ & $0.23$ & -- & -- \\
\midrule
\emph{Extensions} &  &  &  &  &  &  \\
Straightening, embedding & $2.6 \pm 0.9$ & $5 \pm 1$ & $228 \pm 28$ & -- & -- & -- \\
Straightening, prediction & $56.5 \pm 28.3$ & $20 \pm 2$ & $331 \pm 225$ & -- & -- & -- \\
Straightening, $h_t$ & $33.7 \pm 7.4$ & $20 \pm 3$ & $220 \pm 12$ & -- & -- & -- \\
Multi-step prediction, 3 steps & $32.7 \pm 20.4$ & $26 \pm 3$ & $182 \pm 15$ & -- & -- & -- \\
Multi-step prediction, 5 steps & $47.4 \pm 30.9$ & $29 \pm 2$ & $216 \pm 35$ & -- & -- & -- \\
\bottomrule
\end{tabular}

\end{table}

\paragraph{Collapse prevention.} Without \gls{sigreg}, the return on Breakout falls to $4.3$, below DreamerV3 ($7.7$) and R2-Dreamer ($18.1$, \cref{tab:atari-games}). An \gls{ema} target in its place reaches $26.2$, and a stop-gradient without \gls{sigreg} $11.0$. With \gls{sigreg}, a stop-gradient on $p_t$ reaches $71.6\pm51.7$.

\paragraph{Loss weights.} \Gls{sigreg} weights of $0.1$ and $0.3$ lower the return on Breakout to $5.5$ and $10.1$, while a weight of $3$ reaches $75.7\pm51.9$. On the lane merge, the \gls{sigreg} weight changes the success rate by at most $4$ points with maps, and with cameras a weight of $1$ gives the highest success rate ($57.8\%$ against $49.9\%$ and $52.4\%$ for $0.3$ and $3$). Prediction weights of $10$, $20$, and $80$ reach mean returns of $48.0$, $63.9$, and $49.6$ on Breakout, against $91.3$ at $40$, with standard deviations of $37$--$65$ over three seeds.

\paragraph{Variance floor and grounding.} On Breakout, a floor of $\gamma_{\text{var}}=0.05$ reaches a return of $15.8$ and $\gamma_{\text{var}}=0.3$ a return of $85.0$, against $3.8$ without the floor. Grounding from $[h_t, z_t]$ instead of $z_t$ reaches a return of $38.5$. On the lane merge, grounding changes the success rate by less than the spread over seeds ($90.6\%$ against $86.6\%$ without it on maps, $57.8\%$ against $58.1\%$ on cameras).

\paragraph{Temporal straightening and multi-step prediction.} On James Bond, the configuration reaches $199\pm145$. Temporal straightening of the embedding, the prediction, or $h_t$ reaches $220$--$331$, and multi-step prediction over three or five steps reaches $182$ and $216$, all within one standard deviation of the configuration. On Breakout, straightening the embedding lowers the posterior entropy from $19$ to $5$ nats and the return from $91.3$ to $2.6$. Straightening the prediction or $h_t$ reaches $56.5$ and $33.7$.

\paragraph{CARLA.} \Cref{tab:ablation-carla} repeats the \gls{sigreg} weights and the removal of grounding on the navigation and the medium right turn, with three seeds each. With maps, all variants stay within one standard deviation of the configuration on both tasks. With cameras, single seeds fail on the medium right turn. At a \gls{sigreg} weight of $0.3$, one of three seeds reaches $0.4\%$ and the others $73\%$ and $76\%$, against $77$--$88\%$ for the configuration. Without grounding, two of three seeds reach $0\%$ and one $92\%$. Without grounding, the success rate on the navigation falls from $55.3\%$ to $37.5\%$, with a standard deviation of $25.5$ points, and a \gls{sigreg} weight of $3$ reaches $53.6\%$. With a weight of $0.3$, it falls as well, and one seed never reaches the destination: most of its evaluation episodes end at the time limit. An earlier run with the same seed, interrupted and resumed several times, had a much higher final return but stopped before its success rate was logged, so the failure does not occur in every run with this seed.

\begin{table}[h]
  \centering
  \caption{CARLA ablations of the configuration in \cref{tab:configs} on three tasks with maps (O0) and cameras (O2), success rate in \%, mean $\pm$ standard deviation over three seeds. Nav.: navigation. RT: medium right turn. LM: multi-route lane merge.}
  \label{tab:ablation-carla}
  \footnotesize
  \setlength{\tabcolsep}{4pt}
  
\begin{tabular}{lcccccc}
\toprule
Variant & Nav.\ O0 & Nav.\ O2 & RT O0 & RT O2 & LM O0 & LM O2 \\
\midrule
DreamJEPA (\cref{tab:configs}) & $17.7 \pm 12.2$ & $55.3 \pm 16.5$ & $95.3 \pm 3.7$ & $82.7 \pm 5.7$ & $90.6 \pm 5.5$ & $57.8 \pm 4.7$ \\
$\beta_{\text{sig}}=0.3$ & $21.3 \pm 7.0$ & $27.1 \pm 23.9$ & $98.4 \pm 1.0$ & $49.8 \pm 42.9$ & $94.2 \pm 2.6$ & $49.9 \pm 2.6$ \\
$\beta_{\text{sig}}=3$ & $12.9 \pm 10.5$ & $53.6 \pm 21.3$ & $96.0 \pm 1.7$ & $74.8 \pm 11.7$ & $91.3 \pm 3.4$ & $52.4 \pm 13.2$ \\
No grounding & $16.6 \pm 13.8$ & $37.5 \pm 25.5$ & $96.0 \pm 3.4$ & $30.8 \pm 53.4$ & $86.6 \pm 8.9$ & $58.1 \pm 3.2$ \\
\bottomrule
\end{tabular}

\end{table}

\section{Detailed results}
\label{app:per-task}

\Cref{tab:per-task-success,tab:per-task-driving} list the success rate and the driving score of every agent on each of the 15 CARLA tasks at O0 and O2. Both tables use the runs of \cref{fig:carla-suite}, and their last row gives the interquartile mean over tasks and seeds.

\Cref{tab:carla-interaction} compares DreamJEPA with each other agent. It is behind DreamerV3 with maps and ahead with cameras, and the interval of this change excludes zero for both the success rate and the driving score. Per task, DreamJEPA has the higher mean success rate on a minority of the tasks with maps and on a majority with cameras. DreamerV3 is ahead with cameras on overtaking, the stop sign, both versions of lane merge, and the simple right turn. Against R2-Dreamer, DreamJEPA is ahead at both observation levels, and the interval of the change includes zero. The runs therefore do not show that the smaller loss from maps to cameras is specific to DreamJEPA.

\begin{table}[h]
  \centering
  \caption{DreamJEPA against each other agent on the runs of \cref{fig:carla-suite}. Left: difference of the interquartile means in points at O0 and O2, and the change of this difference from O0 to O2, with $95\%$ bootstrap intervals stratified by task. Positive values favour DreamJEPA. Right: number of the 15 tasks on which DreamJEPA's mean over three seeds is higher, equal, or lower, compared at one decimal.}
  \label{tab:carla-interaction}
  \footnotesize
  \setlength{\tabcolsep}{3pt}
  \resizebox{\linewidth}{!}{
\begin{tabular}{llccccc}
\toprule
 & & \multicolumn{3}{c}{Difference of interquartile means} & \multicolumn{2}{c}{Tasks won / tied / lost} \\ \cmidrule(lr){3-5}\cmidrule(lr){6-7}
Metric & DreamJEPA against & O0 & O2 & O2 minus O0 & O0 & O2 \\
\midrule
Success rate & DreamerV3 & $-11.2$ $[-18.7, -4.4]$ & $+21.3$ $[11.9, 30.7]$ & $+32.5$ $[20.7, 44.4]$ & 3 / 0 / 12 & 9 / 1 / 5 \\
 & R2-Dreamer & $+19.0$ $[5.3, 33.0]$ & $+7.1$ $[1.2, 14.5]$ & $-11.8$ $[-27.0, 3.7]$ & 10 / 0 / 5 & 10 / 0 / 5 \\
 & Dreamer-CDP & $+17.5$ $[8.5, 25.9]$ & $+26.9$ $[19.8, 33.6]$ & $+9.3$ $[-1.7, 20.6]$ & 10 / 0 / 5 & 12 / 0 / 3 \\
\midrule Driving score & DreamerV3 & $-5.0$ $[-8.6, -2.6]$ & $+14.3$ $[8.6, 20.1]$ & $+19.2$ $[13.2, 26.0]$ & 4 / 0 / 11 & 9 / 2 / 4 \\
 & R2-Dreamer & $+11.1$ $[4.3, 18.2]$ & $+7.5$ $[2.7, 12.6]$ & $-3.6$ $[-12.3, 4.9]$ & 11 / 0 / 4 & 10 / 2 / 3 \\
 & Dreamer-CDP & $+11.2$ $[6.8, 15.6]$ & $+18.4$ $[14.4, 22.4]$ & $+7.2$ $[1.3, 13.1]$ & 12 / 0 / 3 & 12 / 1 / 2 \\
\bottomrule
\end{tabular}
}
\end{table}

\begin{table}[h]
  \centering
  \caption{Success rate (\%) per CARLA task, mean $\pm$ standard deviation over three seeds. Within each observation level, bold marks the best agent of a task and underlining the second best, compared at one decimal. Last row: interquartile mean over the 15 tasks and three seeds.}
  \label{tab:per-task-success}
  \footnotesize
  \setlength{\tabcolsep}{3pt}
  \resizebox{\linewidth}{!}{
\begin{tabular}{lcccccccc}
\toprule
 & \multicolumn{4}{c}{O0 · privileged map} & \multicolumn{4}{c}{O2 · cameras} \\ \cmidrule(lr){2-5}\cmidrule(lr){6-9}
Task & DreamerV3 & R2-Dreamer & Dreamer-CDP & DreamJEPA & DreamerV3 & R2-Dreamer & Dreamer-CDP & DreamJEPA \\
\midrule
Left turn (simple) & $\mathbf{100.0}$\,{\scriptsize$\pm0.0$} & $\mathbf{100.0}$\,{\scriptsize$\pm0.0$} & \underline{$90.4$}\,{\scriptsize$\pm14.2$} & $66.7$\,{\scriptsize$\pm57.7$} & $\mathbf{100.0}$\,{\scriptsize$\pm0.0$} & \underline{$99.7$}\,{\scriptsize$\pm0.5$} & $77.4$\,{\scriptsize$\pm22.8$} & $\mathbf{100.0}$\,{\scriptsize$\pm0.0$} \\
Left turn (medium) & $\mathbf{91.4}$\,{\scriptsize$\pm2.5$} & $38.6$\,{\scriptsize$\pm45.4$} & $67.2$\,{\scriptsize$\pm18.8$} & \underline{$88.7$}\,{\scriptsize$\pm2.0$} & $21.7$\,{\scriptsize$\pm37.5$} & \underline{$57.6$}\,{\scriptsize$\pm7.4$} & $38.7$\,{\scriptsize$\pm33.5$} & $\mathbf{75.3}$\,{\scriptsize$\pm5.2$} \\
Left turn (hard) & $\mathbf{89.0}$\,{\scriptsize$\pm6.8$} & $52.2$\,{\scriptsize$\pm45.3$} & $39.5$\,{\scriptsize$\pm36.0$} & \underline{$87.1$}\,{\scriptsize$\pm4.1$} & $43.5$\,{\scriptsize$\pm8.7$} & \underline{$58.7$}\,{\scriptsize$\pm12.3$} & $19.7$\,{\scriptsize$\pm17.2$} & $\mathbf{60.3}$\,{\scriptsize$\pm7.1$} \\
Right turn (simple) & $92.1$\,{\scriptsize$\pm13.7$} & $67.6$\,{\scriptsize$\pm56.0$} & \underline{$93.8$}\,{\scriptsize$\pm5.1$} & $\mathbf{100.0}$\,{\scriptsize$\pm0.0$} & $\mathbf{100.0}$\,{\scriptsize$\pm0.0$} & $93.2$\,{\scriptsize$\pm11.8$} & $\mathbf{100.0}$\,{\scriptsize$\pm0.0$} & \underline{$99.2$}\,{\scriptsize$\pm0.7$} \\
Right turn (medium) & $\mathbf{95.4}$\,{\scriptsize$\pm2.2$} & $75.1$\,{\scriptsize$\pm22.0$} & $71.9$\,{\scriptsize$\pm13.0$} & \underline{$95.3$}\,{\scriptsize$\pm3.7$} & $48.0$\,{\scriptsize$\pm42.3$} & $36.9$\,{\scriptsize$\pm34.8$} & \underline{$62.4$}\,{\scriptsize$\pm7.7$} & $\mathbf{82.7}$\,{\scriptsize$\pm5.7$} \\
Right turn (hard) & $\mathbf{96.0}$\,{\scriptsize$\pm3.2$} & $30.0$\,{\scriptsize$\pm51.9$} & $71.6$\,{\scriptsize$\pm21.0$} & \underline{$88.2$}\,{\scriptsize$\pm5.4$} & $47.9$\,{\scriptsize$\pm43.0$} & $27.1$\,{\scriptsize$\pm36.5$} & \underline{$57.2$}\,{\scriptsize$\pm4.0$} & $\mathbf{86.6}$\,{\scriptsize$\pm1.4$} \\
Right turn (multi-route) & \underline{$26.9$}\,{\scriptsize$\pm40.3$} & $0.0$\,{\scriptsize$\pm0.0$} & $0.0$\,{\scriptsize$\pm0.0$} & $\mathbf{37.1}$\,{\scriptsize$\pm36.7$} & $0.0$\,{\scriptsize$\pm0.0$} & \underline{$1.4$}\,{\scriptsize$\pm1.7$} & $0.3$\,{\scriptsize$\pm0.5$} & $\mathbf{41.8}$\,{\scriptsize$\pm34.3$} \\
Lane merge & $\mathbf{93.1}$\,{\scriptsize$\pm2.1$} & $90.7$\,{\scriptsize$\pm8.8$} & $78.2$\,{\scriptsize$\pm14.7$} & \underline{$92.8$}\,{\scriptsize$\pm2.6$} & $\mathbf{85.3}$\,{\scriptsize$\pm2.8$} & $66.3$\,{\scriptsize$\pm5.8$} & \underline{$75.7$}\,{\scriptsize$\pm8.2$} & $63.0$\,{\scriptsize$\pm13.2$} \\
Lane merge (multi-route) & $\mathbf{97.4}$\,{\scriptsize$\pm2.3$} & \underline{$95.6$}\,{\scriptsize$\pm2.9$} & $61.4$\,{\scriptsize$\pm5.8$} & $90.6$\,{\scriptsize$\pm5.5$} & \underline{$59.9$}\,{\scriptsize$\pm7.1$} & $\mathbf{70.9}$\,{\scriptsize$\pm12.5$} & $38.3$\,{\scriptsize$\pm25.7$} & $57.8$\,{\scriptsize$\pm4.7$} \\
Four-lane & $\mathbf{86.5}$\,{\scriptsize$\pm6.6$} & $12.1$\,{\scriptsize$\pm21.0$} & \underline{$31.9$}\,{\scriptsize$\pm15.2$} & $15.3$\,{\scriptsize$\pm13.3$} & $0.0$\,{\scriptsize$\pm0.0$} & \underline{$42.8$}\,{\scriptsize$\pm31.7$} & $1.5$\,{\scriptsize$\pm1.3$} & $\mathbf{54.7}$\,{\scriptsize$\pm41.4$} \\
Overtake & $\mathbf{88.8}$\,{\scriptsize$\pm17.4$} & $81.2$\,{\scriptsize$\pm29.9$} & $57.3$\,{\scriptsize$\pm27.0$} & \underline{$81.7$}\,{\scriptsize$\pm21.1$} & $\mathbf{95.7}$\,{\scriptsize$\pm5.0$} & $61.3$\,{\scriptsize$\pm15.0$} & \underline{$83.5$}\,{\scriptsize$\pm4.4$} & $35.9$\,{\scriptsize$\pm40.6$} \\
Roundabout & $\mathbf{56.0}$\,{\scriptsize$\pm48.6$} & \underline{$0.2$}\,{\scriptsize$\pm0.4$} & \underline{$0.2$}\,{\scriptsize$\pm0.3$} & $0.0$\,{\scriptsize$\pm0.0$} & $0.0$\,{\scriptsize$\pm0.0$} & $\mathbf{44.2}$\,{\scriptsize$\pm38.4$} & $1.4$\,{\scriptsize$\pm2.5$} & \underline{$35.9$}\,{\scriptsize$\pm31.2$} \\
Traffic lights & $\mathbf{60.8}$\,{\scriptsize$\pm14.2$} & $43.7$\,{\scriptsize$\pm2.6$} & $24.9$\,{\scriptsize$\pm3.1$} & \underline{$59.8$}\,{\scriptsize$\pm21.7$} & \underline{$25.4$}\,{\scriptsize$\pm3.8$} & $22.0$\,{\scriptsize$\pm11.3$} & $24.7$\,{\scriptsize$\pm5.1$} & $\mathbf{37.6}$\,{\scriptsize$\pm15.8$} \\
Stop sign & $59.3$\,{\scriptsize$\pm36.7$} & \underline{$66.7$}\,{\scriptsize$\pm10.6$} & $\mathbf{71.3}$\,{\scriptsize$\pm13.3$} & $63.7$\,{\scriptsize$\pm18.8$} & $\mathbf{93.0}$\,{\scriptsize$\pm4.3$} & $71.8$\,{\scriptsize$\pm7.4$} & $63.7$\,{\scriptsize$\pm24.2$} & \underline{$82.8$}\,{\scriptsize$\pm12.3$} \\
Navigation & $\mathbf{65.0}$\,{\scriptsize$\pm13.2$} & $54.6$\,{\scriptsize$\pm15.1$} & \underline{$58.5$}\,{\scriptsize$\pm11.5$} & $17.7$\,{\scriptsize$\pm12.2$} & $1.7$\,{\scriptsize$\pm2.0$} & $\mathbf{72.4}$\,{\scriptsize$\pm11.2$} & $2.2$\,{\scriptsize$\pm2.3$} & \underline{$55.3$}\,{\scriptsize$\pm16.5$} \\
\midrule IQM & $\mathbf{88.5}$ & $58.3$ & $59.8$ & \underline{$77.3$} & $47.3$ & \underline{$61.5$} & $41.8$ & $\mathbf{68.7}$ \\
\bottomrule
\end{tabular}
}
\end{table}

\begin{table}[h]
  \centering
  \caption{Driving score per CARLA task, mean $\pm$ standard deviation over three seeds. Marks and last row as in \cref{tab:per-task-success}. On overtaking, the driving score of every run equals its success rate to within one point, so the row almost repeats that of \cref{tab:per-task-success}.}
  \label{tab:per-task-driving}
  \footnotesize
  \setlength{\tabcolsep}{3pt}
  \resizebox{\linewidth}{!}{
\begin{tabular}{lcccccccc}
\toprule
 & \multicolumn{4}{c}{O0 · privileged map} & \multicolumn{4}{c}{O2 · cameras} \\ \cmidrule(lr){2-5}\cmidrule(lr){6-9}
Task & DreamerV3 & R2-Dreamer & Dreamer-CDP & DreamJEPA & DreamerV3 & R2-Dreamer & Dreamer-CDP & DreamJEPA \\
\midrule
Left turn (simple) & $\mathbf{100.0}$\,{\scriptsize$\pm0.0$} & $\mathbf{100.0}$\,{\scriptsize$\pm0.0$} & \underline{$98.0$}\,{\scriptsize$\pm3.3$} & $95.5$\,{\scriptsize$\pm7.7$} & $\mathbf{100.0}$\,{\scriptsize$\pm0.0$} & $\mathbf{100.0}$\,{\scriptsize$\pm0.0$} & \underline{$96.5$}\,{\scriptsize$\pm3.9$} & $\mathbf{100.0}$\,{\scriptsize$\pm0.0$} \\
Left turn (medium) & $\mathbf{94.6}$\,{\scriptsize$\pm1.6$} & $61.6$\,{\scriptsize$\pm29.9$} & $79.5$\,{\scriptsize$\pm12.5$} & \underline{$92.9$}\,{\scriptsize$\pm1.5$} & $56.0$\,{\scriptsize$\pm20.1$} & \underline{$72.6$}\,{\scriptsize$\pm5.3$} & $59.7$\,{\scriptsize$\pm22.7$} & $\mathbf{84.5}$\,{\scriptsize$\pm3.4$} \\
Left turn (hard) & $\mathbf{93.3}$\,{\scriptsize$\pm4.3$} & $69.5$\,{\scriptsize$\pm28.9$} & $61.8$\,{\scriptsize$\pm22.3$} & \underline{$92.0$}\,{\scriptsize$\pm2.7$} & $63.1$\,{\scriptsize$\pm5.5$} & \underline{$73.0$}\,{\scriptsize$\pm8.1$} & $47.2$\,{\scriptsize$\pm11.2$} & $\mathbf{73.9}$\,{\scriptsize$\pm5.0$} \\
Right turn (simple) & \underline{$99.5$}\,{\scriptsize$\pm0.8$} & $94.4$\,{\scriptsize$\pm9.7$} & $99.2$\,{\scriptsize$\pm0.6$} & $\mathbf{100.0}$\,{\scriptsize$\pm0.0$} & $\mathbf{100.0}$\,{\scriptsize$\pm0.0$} & \underline{$99.6$}\,{\scriptsize$\pm0.7$} & $\mathbf{100.0}$\,{\scriptsize$\pm0.0$} & $\mathbf{100.0}$\,{\scriptsize$\pm0.0$} \\
Right turn (medium) & \underline{$96.9$}\,{\scriptsize$\pm1.6$} & $86.4$\,{\scriptsize$\pm11.1$} & $85.1$\,{\scriptsize$\pm6.8$} & $\mathbf{97.3}$\,{\scriptsize$\pm2.3$} & $70.6$\,{\scriptsize$\pm26.7$} & $62.0$\,{\scriptsize$\pm22.5$} & \underline{$78.6$}\,{\scriptsize$\pm5.0$} & $\mathbf{90.2}$\,{\scriptsize$\pm3.8$} \\
Right turn (hard) & $\mathbf{97.0}$\,{\scriptsize$\pm2.4$} & $61.9$\,{\scriptsize$\pm28.3$} & $83.9$\,{\scriptsize$\pm12.7$} & \underline{$92.9$}\,{\scriptsize$\pm4.0$} & $67.7$\,{\scriptsize$\pm29.0$} & $56.3$\,{\scriptsize$\pm24.5$} & \underline{$75.4$}\,{\scriptsize$\pm1.9$} & $\mathbf{91.4}$\,{\scriptsize$\pm1.0$} \\
Right turn (multi-route) & \underline{$52.3$}\,{\scriptsize$\pm28.6$} & $36.7$\,{\scriptsize$\pm1.2$} & $36.8$\,{\scriptsize$\pm1.7$} & $\mathbf{56.6}$\,{\scriptsize$\pm23.7$} & \underline{$40.3$}\,{\scriptsize$\pm0.7$} & $36.8$\,{\scriptsize$\pm1.5$} & \underline{$40.3$}\,{\scriptsize$\pm4.1$} & $\mathbf{65.4}$\,{\scriptsize$\pm19.3$} \\
Lane merge & $\mathbf{96.8}$\,{\scriptsize$\pm1.2$} & $95.1$\,{\scriptsize$\pm1.1$} & $84.3$\,{\scriptsize$\pm11.0$} & \underline{$95.6$}\,{\scriptsize$\pm1.4$} & $\mathbf{91.9}$\,{\scriptsize$\pm1.6$} & $80.2$\,{\scriptsize$\pm3.6$} & \underline{$85.0$}\,{\scriptsize$\pm5.5$} & $80.2$\,{\scriptsize$\pm7.0$} \\
Lane merge (multi-route) & $\mathbf{98.3}$\,{\scriptsize$\pm0.9$} & \underline{$96.5$}\,{\scriptsize$\pm2.8$} & $79.6$\,{\scriptsize$\pm5.1$} & $94.9$\,{\scriptsize$\pm3.1$} & \underline{$80.3$}\,{\scriptsize$\pm3.1$} & $\mathbf{84.0}$\,{\scriptsize$\pm6.4$} & $65.3$\,{\scriptsize$\pm13.7$} & $74.7$\,{\scriptsize$\pm3.1$} \\
Four-lane & $\mathbf{91.1}$\,{\scriptsize$\pm3.6$} & $46.0$\,{\scriptsize$\pm26.3$} & \underline{$73.6$}\,{\scriptsize$\pm10.2$} & $69.0$\,{\scriptsize$\pm17.9$} & $25.9$\,{\scriptsize$\pm1.1$} & \underline{$73.6$}\,{\scriptsize$\pm21.0$} & $32.1$\,{\scriptsize$\pm2.8$} & $\mathbf{74.8}$\,{\scriptsize$\pm28.8$} \\
Overtake & $\mathbf{88.5}$\,{\scriptsize$\pm17.9$} & $81.2$\,{\scriptsize$\pm29.9$} & $57.3$\,{\scriptsize$\pm27.0$} & \underline{$81.7$}\,{\scriptsize$\pm21.1$} & $\mathbf{95.7}$\,{\scriptsize$\pm5.0$} & $61.3$\,{\scriptsize$\pm15.0$} & \underline{$83.5$}\,{\scriptsize$\pm4.4$} & $35.9$\,{\scriptsize$\pm40.6$} \\
Roundabout & $\mathbf{68.3}$\,{\scriptsize$\pm36.8$} & \underline{$38.9$}\,{\scriptsize$\pm11.9$} & $33.2$\,{\scriptsize$\pm8.2$} & $34.0$\,{\scriptsize$\pm0.5$} & $32.1$\,{\scriptsize$\pm0.8$} & $\mathbf{65.3}$\,{\scriptsize$\pm19.5$} & $30.4$\,{\scriptsize$\pm4.2$} & \underline{$53.0$}\,{\scriptsize$\pm21.4$} \\
Traffic lights & $\mathbf{72.3}$\,{\scriptsize$\pm6.3$} & $65.1$\,{\scriptsize$\pm1.2$} & $44.4$\,{\scriptsize$\pm1.3$} & \underline{$70.7$}\,{\scriptsize$\pm16.4$} & \underline{$51.0$}\,{\scriptsize$\pm7.7$} & $36.3$\,{\scriptsize$\pm7.7$} & $43.8$\,{\scriptsize$\pm3.1$} & $\mathbf{51.1}$\,{\scriptsize$\pm10.9$} \\
Stop sign & $82.3$\,{\scriptsize$\pm10.0$} & $78.6$\,{\scriptsize$\pm6.9$} & \underline{$83.6$}\,{\scriptsize$\pm5.4$} & $\mathbf{85.0}$\,{\scriptsize$\pm5.8$} & $\mathbf{95.5}$\,{\scriptsize$\pm2.8$} & $81.8$\,{\scriptsize$\pm4.8$} & $84.2$\,{\scriptsize$\pm8.4$} & \underline{$89.0$}\,{\scriptsize$\pm7.8$} \\
Navigation & $\mathbf{84.6}$\,{\scriptsize$\pm4.4$} & $75.3$\,{\scriptsize$\pm7.4$} & \underline{$78.9$}\,{\scriptsize$\pm6.4$} & $60.1$\,{\scriptsize$\pm8.0$} & $29.4$\,{\scriptsize$\pm7.5$} & \underline{$93.0$}\,{\scriptsize$\pm4.1$} & $31.6$\,{\scriptsize$\pm8.6$} & $\mathbf{94.9}$\,{\scriptsize$\pm1.8$} \\
\midrule IQM & $\mathbf{93.6}$ & $77.5$ & $77.4$ & \underline{$88.6$} & $68.7$ & \underline{$75.5$} & $64.6$ & $\mathbf{82.9}$ \\
\bottomrule
\end{tabular}
}
\end{table}

\providecommand{\qualfigure}[2]{%
  \IfFileExists{figures/#1.pdf}{\includegraphics[width=\linewidth]{#1.pdf}}{%
    \begin{tcolorbox}[colback=gray!6, colframe=gray!50, arc=2pt, boxrule=0.6pt, halign=center]
      \textcolor{gray}{Planned figure \texttt{\detokenize{#1}} (\texttt{make plots ONLY=\detokenize{#1}})}\\[2pt]
      \small #2
    \end{tcolorbox}}}

\section{What the camera latents keep}
\label{app:qualitative}

From maps to cameras, DreamerV3 loses $47$ to $70$ points on three tasks on which DreamJEPA loses at most $14$ points or gains (\cref{sec:carla}). With three seeds per task, DreamerV3 falls from $65\%$ to $2\%$ on open navigation, from $91\%$ to $22\%$ on the medium left turn, and from $95\%$ to $48\%$ on the medium right turn, while DreamJEPA goes from $18\%$ to $55\%$, $89\%$ to $75\%$, and $95\%$ to $83\%$. Overtaking reverses the pattern: DreamerV3 goes from $89\%$ to $96\%$ and DreamJEPA from $82\%$ to $36\%$. This appendix asks what the two latent states keep from the cameras that could explain this. We analyse the frozen world models and policies after 200k steps, seeds 0--2, at O0 and O2, on these four tasks. Every model reads the same recorded episodes (\cref{app:qual-recording}). Each analysis below states its hypothesis, its method and controls, and the figure or table that reports it. R2-Dreamer undergoes the same analyses as a second decoder-free reference. Numbers are the mean $\pm$ standard deviation over the three training seeds of each agent, and the untrained model is a single network per observation level.

The working hypothesis is that DreamerV3's camera latent spends its capacity on what dominates the pixels, such as weather, sky, and road texture, and keeps too little of the other vehicles and the route, whereas DreamJEPA's latent keeps what predicts the next embedding, which in traffic includes the other vehicles. Each analysis tests one consequence of this hypothesis and would contradict it with a specific outcome.

\paragraph{Summary of the findings.} The clearest result concerns the route, not the traffic. On open navigation, DreamerV3's camera policy puts $0.03\pm0.01$ of its occlusion sensitivity on the route vector, less than the untrained network ($0.10$), while DreamJEPA puts $0.62\pm0.07$ and R2-Dreamer $0.37\pm0.07$ there. The route that DreamerV3's camera world model receives as an input is also hard to read from its latent state: a linear probe recovers the next route waypoints from its posterior with $R^2=0.17\pm0.03$, below the untrained network ($0.54$), and from $1.5$\,s of imagination with $0.04\pm0.05$, against $0.54\pm0.03$ for DreamJEPA and $0.34\pm0.02$ for R2-Dreamer. With maps, all three agents reach similar route scores after $1.5$\,s ($0.29$--$0.42$). A latent state from which the route can hardly be read and a policy that is barely sensitive to it are consistent with DreamerV3 driving but not navigating on cameras. Second, DreamerV3's camera latent is organized by weather more than DreamJEPA's. Its posterior predicts the weather preset almost perfectly on the turns and on overtaking ($1.00$), and a vote of its ten nearest neighbours predicts it with accuracy $0.52$--$0.96$ across the four tasks, against $0.30$--$0.43$ for DreamJEPA and $0.33$--$0.64$ for R2-Dreamer (chance $0.2$). Weather is easy to read from camera images even for an untrained encoder, so the difference is that the weather is harder to read from DreamJEPA's posterior, not that DreamerV3 learns it. Third, on the two medium turns, DreamJEPA's policy attends to vehicles about twice as much as their area share ($1.96\pm0.05$ on the left turn and $1.89\pm0.29$ on the right turn), DreamerV3's and R2-Dreamer's little more than an untrained network ($1.08$--$1.35$), and probes read more of the traffic from DreamJEPA's posterior and from $1.5$\,s of its imagination. The traffic evidence is weaker than the route evidence: the gap in occupancy probes is about as large with maps as with cameras, a frozen decoder draws most vehicles from both camera latents, and on open navigation no probe reads the occupancy from the camera posterior of any agent, so the occupancy probes do not account for the gap on open navigation. Overtaking, the counter-example, partly fits the explanation: there DreamJEPA's camera latent keeps fewer vehicles than DreamerV3's, and DreamerV3's policy uses the route ($0.19\pm0.06$). It also shows that the weather signal alone does not predict failure, because DreamerV3 keeps the weather on overtaking and still succeeds.

\subsection{Common recording}
\label{app:qual-recording}

For each task, we record up to 100 episodes and about 25k observations with the DreamerV3 O0 policy of the seed with the highest success on that task. At every step, the recorder replaces the policy's action with a uniformly random one of the 15 actions with probability $0.2$, so that the episodes also contain states that a successful policy avoids. Because the driver reads the privileged map, the recording covers drives on every task, including the tasks on which a camera agent fails, with goal completion between $26\%$ and $67\%$ (\cref{tab:qual-recording}). Each step stores the O0, O1, and O2 observations of the same simulator state, the executed action, the reward, and the termination flag. It also stores ground truth: the ego position, heading, and speed, the positions of the other vehicles in the ego frame, the route waypoints, and the weather preset of the episode, sampled from the five O2 presets. We split each recording by whole episode, the first $70\%$ for training the readouts and the rest for testing. The last $15\%$ of all episodes within the training part select the ridge penalties and stop the training of \gls{mlp} probes. O0 models read the \gls{bev}, and O2 models read the cameras and the route vector. Each model filters the recorded observation and action sequence with its own \gls{rssm} from the start of the episode, so that the posterior at every step has its full history. All scores are on the test episodes. Eight test frames, fixed by index, serve as examples for every model. They lie at least 16 steps after the start and 15 steps before the end of an episode and preferably show a vehicle within 20\,m. \Cref{tab:qual-recording} lists the recordings. Open navigation has long episodes, so its recording reaches about 25k observations after 58 episodes.

A single recording per task limits which states the analysis covers. There is one recording per task, driven by a DreamerV3 policy that reads the map, so the states are those this policy and its random actions visit, not those that each camera agent would reach. The episodes on the turns end in a collision in about $40\%$ of cases. On open navigation, $5\%$ of the episodes do. A vehicle is inside the $8\times8$ grid around the ego vehicle in $41\%$ of the frames of open navigation and in $60$--$69\%$ of the frames of the other tasks.

\begin{table}[h]
  \centering
  \caption{Recordings for the analyses in \cref{app:qualitative}: driver seed, episodes and observations per split, and the share of episodes in which the driver reached the goal despite its $20\%$ random actions. The driver is the DreamerV3 O0 policy of the given seed.}
  \label{tab:qual-recording}
  \small
  \begin{tabular}{@{}lcccc@{}}
    \toprule
    Task & Driver seed & Episodes (train / test) & Observations (train / test) & Goal reached \\
    \midrule
    Open navigation      & 1 & 41 / 17 & 17{,}603 / 7{,}559 & $26\%$ \\
    Medium left turn     & 2 & 70 / 30 & 17{,}497 / 7{,}605 & $58\%$ \\
    Medium right turn    & 2 & 70 / 30 & 13{,}379 / 6{,}061 & $56\%$ \\
    Overtaking           & 0 & 59 / 25 & 17{,}412 / 7{,}640 & $67\%$ \\
    \bottomrule
  \end{tabular}
\end{table}

\subsection{Occlusion saliency}
\label{app:qual-saliency}

\paragraph{Hypothesis.} If DreamerV3's camera latent keeps less of the traffic than DreamJEPA's, its policy and its posterior should respond less to the image regions that show other vehicles than DreamJEPA's do.

\paragraph{Method.} We measure saliency by occlusion \citep{greydanus_visualizing_2018}. For a test frame $t$, we perturb one $8\times8$ patch of one camera image, centred every 4 pixels from pixel 2 and clipped at the image border, which gives a $24\times24$ map per $96\times96$ camera. Only frame $t$ is perturbed. The recurrent state $h_t$ comes unchanged from filtering the episode up to $t-1$, so only $z_t$ responds. We adapt the perturbation of \citet{greydanus_visualizing_2018}, which blends in a Gaussian-blurred copy of the image through a smooth Gaussian mask: we replace the hard-edged patch by the same patch of the blurred copy ($\sigma=3$ pixels). Policy saliency is half the squared change in the actor's log-probabilities, averaged over 16 samples of $z_t$ whose noise is shared between the clean and the perturbed frame to reduce sampling noise. Latent saliency is the Euclidean norm of the change in the posterior class probabilities of $z_t$. On the O0 \gls{bev}, the same procedure gives a $32\times32$ map. As a check that does not depend on the perturbation, we compare the occlusion maps with gradient$\times$input maps of the policy. Their per-frame rank correlation is $0.12$--$0.41$ at O2 on open navigation and the two turns and $0.30$--$0.58$ at O0, but around zero for DreamerV3 at O2 on overtaking ($-0.03\pm0.02$). The maps therefore agree only weakly to moderately with gradient$\times$input, and we draw conclusions from the aggregate shares below rather than from single maps.

\paragraph{Quantities.} The saliency share of an input group is the effect of replacing that whole group, one camera image or the route vector of ten waypoints and the ego speed, by its mean over the training frames, divided by the sum of the effects of the four cameras and the route, so that the five shares sum to one. The vehicle ratio is the share of saliency in the image columns that show a vehicle within $40$\,m, divided by the fraction of all columns that these columns take up. We find these columns from the ground-truth bearing of each vehicle in the ego frame, widened by $\pm\arctan(2.5\,\text{m}/d)$ at distance $d$, and the yaw and field of view of each camera. The columns ignore occlusion by buildings or other vehicles and the vertical position in the image. A ratio of 1 means no preference for vehicles. On the \gls{bev}, the ratio uses the vehicle pixels of the map. Both quantities are averaged over 64 test frames per task, the eight example frames and 56 random ones, and the vehicle ratio over those among them with a vehicle in view.

\paragraph{Controls.} The untrained world model gives the saliency of an architecture that has learned nothing. The vehicle ratio at O0 shows how sensitive a policy is to vehicles when they are drawn explicitly. \Cref{fig:qual-saliency} shows example frames, and \cref{fig:qual-saliency-shares} the shares and vehicle ratios.

\paragraph{Results.} On open navigation, DreamerV3's camera policy puts only $0.03\pm0.01$ of its saliency on the route vector (\cref{fig:qual-saliency-shares}), while DreamJEPA's policy puts most of its sensitivity on it ($0.62\pm0.07$) and R2-Dreamer's a third ($0.37\pm0.07$). DreamerV3's posterior also responds little to the route ($0.05\pm0.01$, DreamJEPA $0.41\pm0.05$). DreamerV3's route share is also low on the turns ($0.02\pm0.02$ on the left turn and $0.04\pm0.00$ on the right turn) but not on overtaking ($0.19\pm0.06$), the only one of the four tasks it solves on cameras ($95.7\%$). R2-Dreamer's policy puts $0.29$--$0.37$ on the route on every task, and DreamJEPA's $0.22$--$0.24$ outside open navigation. On the medium turns, DreamJEPA's camera policy concentrates on vehicles ($1.96\pm0.05$ on the left turn and $1.89\pm0.29$ on the right turn), while DreamerV3's ($1.35\pm0.03$ and $1.08\pm0.06$) and R2-Dreamer's ($1.09\pm0.04$ and $1.18\pm0.10$) are close to the untrained network ($1.06$ and $0.93$). With maps, DreamJEPA attends to vehicles most ($5.34\pm1.00$ and $4.71\pm0.25$, DreamerV3 $1.98\pm0.07$ and $1.36\pm0.12$, R2-Dreamer $0.92\pm0.21$ and $1.18\pm0.18$). On open navigation, the vehicle ratios of all agents are $1.1$--$1.2$ at O2 and do not separate them. On overtaking, all camera policies attend to vehicles, DreamJEPA slightly more ($1.61\pm0.11$ against $1.41\pm0.01$ for DreamerV3 and $1.37\pm0.02$ for R2-Dreamer), although DreamJEPA succeeds there in only $35.9\%$ of the episodes.

\begin{figure}[h]
  \centering
  \qualfigure{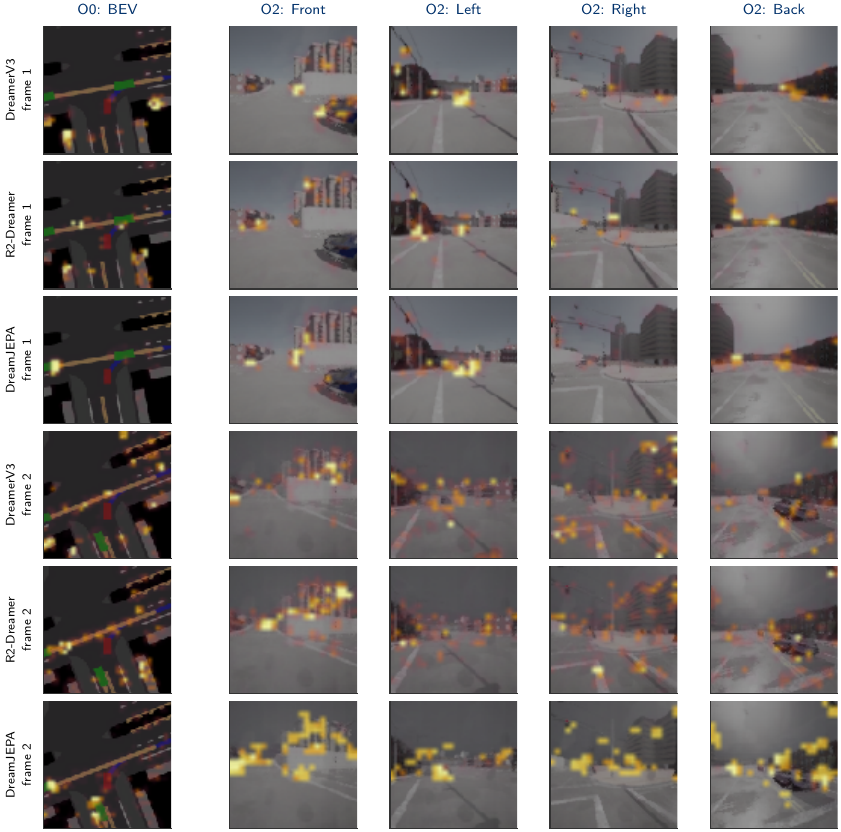}{Two test frames of the medium right turn. Per frame, one row each for DreamerV3, R2-Dreamer and DreamJEPA. Left: policy saliency of the O0 model on the BEV. Right: policy saliency of the O2 model on the front, left, right, and back cameras.}
  \caption{Policy saliency by occlusion on two test frames of the medium right turn, seed 0: example frames 2 and 6 of 8, chosen because a vehicle crosses in front at the junction (frame 1) or follows in the back camera (frame 2). For each frame and agent: the saliency of the O0 model on the \gls{bev} (left) and of the O2 model on the four cameras (right), normalized per model and frame. Single maps agree only weakly with gradient$\times$input (rank correlation $0.12$--$0.41$ at O2 on open navigation and the turns), so read them together with \cref{fig:qual-saliency-shares}.}
  \label{fig:qual-saliency}
\end{figure}

\begin{figure}[h]
  \centering
  \qualfigure{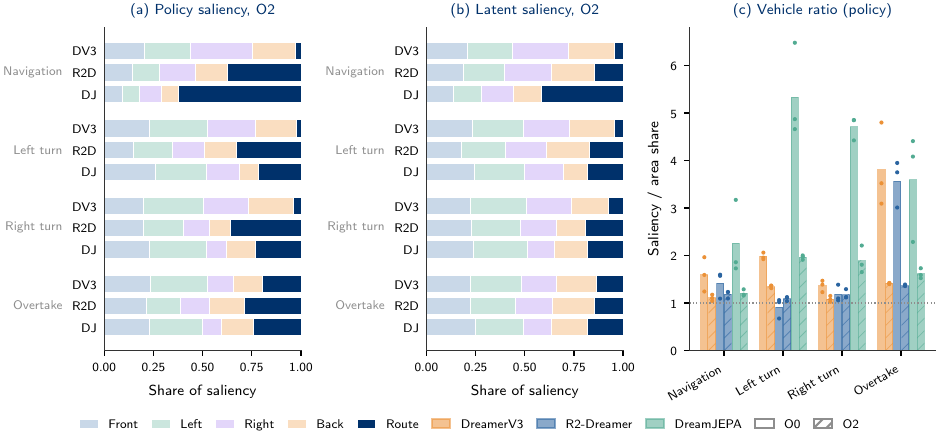}{(a), (b) Stacked bars per task and agent at O2: share of policy and latent saliency on each camera and on the route vector. (c) Vehicle ratio of the policy saliency at O0 and O2 per task and agent, seeds as dots.}
  \caption{Occlusion saliency of the policy and the latent. (a) Policy and (b) latent saliency shares of the four cameras and the route vector at O2, mean over three seeds. (c) Vehicle ratio of the policy saliency at O0 and O2, the saliency share on vehicle pixels (O0) or on columns with a vehicle within $40$\,m (O2) over their area share. Dots are seeds, and the dotted line marks no preference. DreamerV3 puts little weight on the route except on overtaking, and DreamJEPA's camera policy attends to vehicles on the turns.}
  \label{fig:qual-saliency-shares}
\end{figure}

\subsection{Linear and nonlinear probes}
\label{app:qual-probes}

\paragraph{Hypothesis.} If the camera latent of DreamerV3 lacks traffic and route information, probes should predict these targets less accurately from DreamerV3 than from DreamJEPA at O2, but not at O0. If instead DreamerV3 keeps the information in a form that a linear readout cannot use, an \gls{mlp} probe should close the gap.

\paragraph{Method.} A probe is a readout trained on the states of a frozen world model to predict a quantity from the simulator \citep{alain_understanding_2016}. Its score on held-out episodes measures how well the readout predicts that quantity from the state. We probe five stages of each world model on the recordings of \cref{app:qual-recording}. The encoder output $e_t$ embeds the current observation $o_t$. The posterior state $[z_t,h_t]$, which the actor and the critic read, joins the recurrent state $h_t$ with the categorical state $z_t$ inferred from $h_t$ and $e_t$. The prior state $[\hat z_t,h_t]$ replaces $z_t$ with $\hat z_t$, the dynamics prediction made from $h_t$ before $o_t$ is seen. For $z_t$ and $\hat z_t$, the probes read the categorical probabilities rather than a sample. Each model filters the recorded episode from its first step, so $h_t$ summarizes the full history. An imagined state at step $t$ starts from the posterior at step $t-k$ and rolls the dynamics forward for $k$ steps with the recorded actions and without observations, for $k=5$ and $k=15$ ($0.5$\,s and $1.5$\,s at 10\,Hz). It is probed against the ground truth at step $t$, and steps with $t-k$ before the start of the episode are left out. The targets are the ego speed, the distance to the nearest vehicle, the $8\times8$ occupancy grid over $\pm16$\,m around the ego vehicle, the occupancy of four sectors that match the fields of view of the front, left, right, and back cameras ($1-d/(40\,\mathrm{m})$ for the nearest vehicle in the sector, $0$ if none), a collision within the next second, the return-to-go (the sum of future rewards discounted with the critic's $\gamma=1-1/333$), the next route waypoints, and the direction of the next turn (left, straight, or right, from the heading change over the next 40\,m of the route). The weather preset is a nuisance target. A latent that predicts it well spends capacity on appearance that does not matter for driving. Linear probes are ridge regressions, or ridge classifiers for the classes, with the penalty selected on held-out training episodes. \Gls{mlp} probes have two hidden layers of width 256 with ReLU, trained with AdamW and early stopping on the same held-out episodes. We report $R^2$ for regression targets and accuracy for classes.

\paragraph{Controls.} The untrained world model serves as a reference for each target. A nonlinear probe can find information that the policy, which reads the latent through its own \gls{mlp}, may or may not use, and how much a nonlinear readout gains over a linear one depends on the geometry of the representation, as \citet{balestriero_lejepa_2025} analyse for nearest-neighbour and kernel readouts. We therefore treat linear probes as the primary readout and the \gls{mlp} probes as a check whether a nonlinear readout finds more. At O2, the route and the ego speed are inputs of the world model, so they can be read from the encoder output and the posterior without being learned: on the turns, the untrained network reaches $R^2>0.9$ for the route from its posterior. For these two targets, only the prior and the imagined states test whether the model keeps them without the current observation. The next turn is not informative either: on the turns, every model including the untrained network predicts it from the posterior with accuracy $0.99$, and on open navigation every model lies between $0.88$ and $0.94$ against $0.91$ for the majority class, so \cref{fig:qual-probes} omits it. The \gls{mlp} probes are trained once per model, so their variance over probe initializations is not included. \Cref{fig:qual-probes} shows the results.

\begin{figure}[h]
  \centering
  \includegraphics[width=\linewidth]{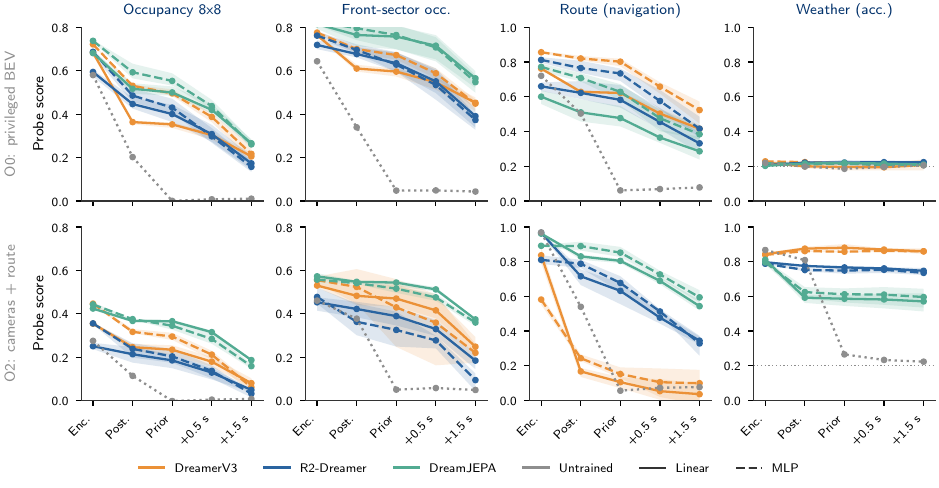}
  \caption{Probe scores along the frozen world model, from the encoder output through the posterior and prior to $0.5$\,s and $1.5$\,s of imagination, with maps (top) and cameras (bottom). Occupancy and weather are averaged over open navigation and the medium left and right turns, and the route is shown for open navigation, where the destination changes every episode. Solid lines show linear probes, dashed lines \gls{mlp} probes, and dotted lines the untrained model. Lines are the mean over three trained seeds, and bands show their range. The untrained reference is a single network. Occupancy and route are scored by $R^2$, and the weather by accuracy, with chance dotted. With cameras, the route is an input, and it can be read less accurately from DreamerV3's posterior than from its encoder output.}
  \label{fig:qual-probes}
\end{figure}

\paragraph{Results.} The route separates the agents on open navigation, the one task whose destination changes every episode (\cref{fig:qual-probes}, third column). With cameras, a linear probe reads the route vector from DreamerV3's encoder output ($R^2=0.84\pm0.04$), but from its posterior less accurately than from the untrained network's ($0.17\pm0.03$ against $0.54$), and from its imagination after $1.5$\,s hardly at all ($0.04\pm0.05$). From DreamJEPA, it reads the route in the posterior ($0.83\pm0.02$) and after $1.5$\,s ($0.54\pm0.03$), and R2-Dreamer lies in between ($0.72\pm0.05$ and $0.34\pm0.02$). With maps, the three agents are closer ($0.29$--$0.42$ after $1.5$\,s), and in none is the route as hard to read as in DreamerV3's camera posterior. The weather preset is readable from every camera encoder, including the untrained one ($0.61$ on open navigation and $0.97$--$1.00$ on the other tasks). A linear probe reads it from DreamerV3's posterior ($0.63\pm0.03$ on open navigation and $1.00$ on the turns and on overtaking), from R2-Dreamer's about as well as from the untrained network's ($0.48\pm0.03$ and $0.83$--$0.92$), and less accurately from DreamJEPA's ($0.44\pm0.03$ on open navigation, $0.72\pm0.04$ on the left turn, $0.62\pm0.08$ on the right turn, and $0.57\pm0.09$ on overtaking). For traffic, on the two turns, DreamJEPA's posterior predicts the occupancy grid better than DreamerV3's at O2 (\cref{fig:qual-probes}, first column, $R^2=0.58\pm0.01$ against $0.40\pm0.01$ on the left turn and $0.49\pm0.01$ against $0.35\pm0.01$ on the right turn, R2-Dreamer $0.31\pm0.04$ and $0.29\pm0.05$), and the gap persists after $1.5$\,s of imagination ($0.32\pm0.01$ against $0.15\pm0.03$, and $0.23\pm0.00$ against $0.15\pm0.01$) and with \gls{mlp} probes ($0.65\pm0.01$ against $0.54\pm0.02$, and $0.55\pm0.01$ against $0.45\pm0.01$). With maps, however, the linear gap is as large or larger ($0.67\pm0.01$ against $0.44\pm0.00$, and $0.53\pm0.01$ against $0.39\pm0.02$), so it is not specific to cameras. From maps to cameras, the occupancy $R^2$ of the \gls{mlp} probes falls more for DreamerV3 than for DreamJEPA on both turns ($0.56\to0.45$ against $0.59\to0.55$ on the right turn, $0.69\to0.54$ against $0.74\to0.65$ on the left turn). The same holds for a collision within the next second: DreamJEPA's posterior predicts it better at O2 ($0.51\pm0.07$ against $0.30\pm0.04$ on the left turn, $0.60\pm0.03$ against $0.30\pm0.04$ on the right turn), but by about as much or more at O0 ($0.52\pm0.03$ against $0.32\pm0.01$, and $0.69\pm0.02$ against $0.27\pm0.10$). On open navigation, no camera latent predicts the occupancy grid ($R^2\le0.04$), although a vehicle is inside the grid in $41\%$ of the frames and the map latents reach $0.26$--$0.43$. Collisions are rare there ($5\%$ of the episodes), and the linear collision probe of every model has a negative mean $R^2$.

\subsection{Frozen decoders}
\label{app:qual-decoder}

\paragraph{Hypothesis.} If DreamJEPA's camera latent keeps the positions of other vehicles, a decoder trained on it should draw the other vehicles in the privileged map. DreamerV3 reconstructs the cameras during training, so a decoder from its camera latent should recover the camera images well, but, under our hypothesis, fewer of the vehicles in the map.

\paragraph{Method.} For every frozen model, we train a new ConvDecoder of the DreamerV3 architecture on the frozen posterior $[z_t,h_t]$ of the training episodes, with Adam for 4000 steps with a batch size of 64. No gradient reaches the world model. The decoder predicts (a) the O0 \gls{bev} of the same step or (b) the four camera images. From an O2 model, the \gls{bev} decoder tests whether the road layout, the other vehicles, and the route can be reconstructed from the camera latent. From an O0 model, it gives a reference, because that latent was trained on the map itself. We report the pixel \gls{mse} and, for the \gls{bev}, the precision and recall of vehicle pixels. CarDreamer draws other vehicles in pure green, so we take as vehicle pixels those whose green channel exceeds the larger of red and blue by more than half the range, which excludes the lane markings, the ego vehicle, and the route. A blurry decode can miss vehicle pixels even where it places the vehicle correctly, so we also report the object recall, the share of ground-truth vehicles of which the decoded map draws at least one pixel.

\paragraph{Controls.} The untrained world model serves as a reference. A decoder that draws the road layout but no vehicles still has a low \gls{mse}, because vehicles cover few pixels, so we treat vehicle recall, at the pixel and the object level, as the primary score. The decoders are trained once per model. \Cref{fig:qual-decoder} shows decoded maps, and \cref{fig:qual-decoding-metrics} (a)--(c) the scores.

\paragraph{Results.} The frozen decoders do not support the hypothesis as strongly as the probes. On the turns, the decoders recover most vehicles from the camera latents of all three agents: on the right turn, the decoded maps contain $0.82\pm0.01$ of the true vehicles for DreamerV3, $0.85\pm0.01$ for DreamJEPA, and $0.70\pm0.03$ for R2-Dreamer, against $0.91$, $0.89$, and $0.78$ from the map latents, and on the left turn $0.80\pm0.02$, $0.84\pm0.01$, and $0.65\pm0.05$, against $0.90$, $0.88$, and $0.82$. Pixel recall on the right turn is $0.56\pm0.02$, $0.59\pm0.01$, and $0.41\pm0.04$. DreamerV3 thus loses somewhat more from maps to cameras than DreamJEPA, but the decoder still recovers most vehicles from its camera latent (object recall $0.80$--$0.82$, \cref{fig:qual-decoder}). As expected, the camera decoder recovers the images best from DreamerV3's latent (\gls{mse} $0.002$ against $0.005$ for DreamJEPA on the right turn). On open navigation, the camera latents recover few vehicles (object recall $0.16$--$0.20$, against $0.66$--$0.71$ with maps), which matches the probes.

\begin{figure}[h]
  \centering
  \qualfigure{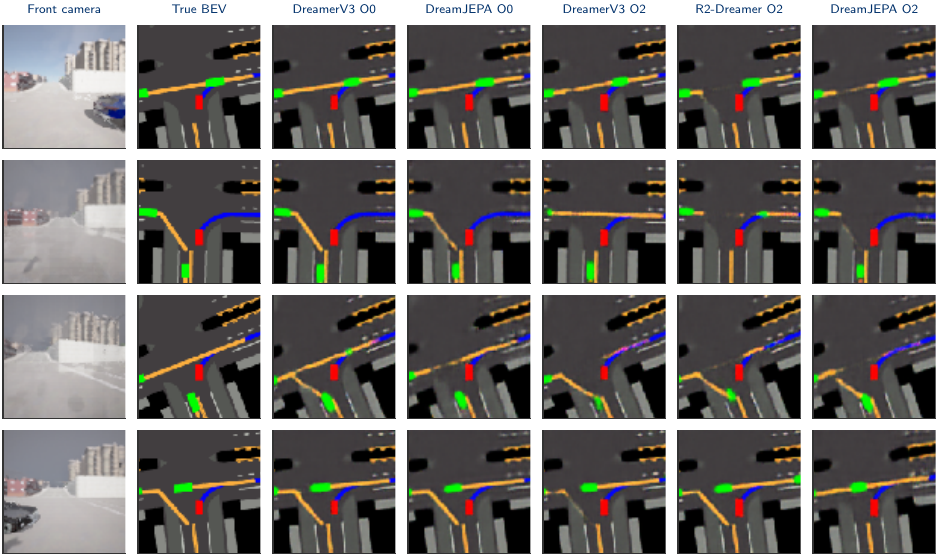}{Four test frames of the medium right turn. Columns: front camera, true BEV, BEV decoded from DreamerV3 O0, DreamJEPA O0, DreamerV3 O2, R2-Dreamer O2, DreamJEPA O2.}
  \caption{The privileged map decoded from frozen latents on four test frames of the medium right turn, seed 0 (example frames 2, 4, 6, and 7 of 8, chosen for vehicles near the ego vehicle at the junction). From left to right: the front camera, the true O0 \gls{bev}, and the \gls{bev} decoded from the posterior of DreamerV3 and DreamJEPA at O0 and of DreamerV3, R2-Dreamer, and DreamJEPA at O2. Only the decoder is trained. In these frames, every camera decoder draws the road layout, the route, and most nearby vehicles.}
  \label{fig:qual-decoder}
\end{figure}

\begin{figure}[h]
  \centering
  \qualfigure{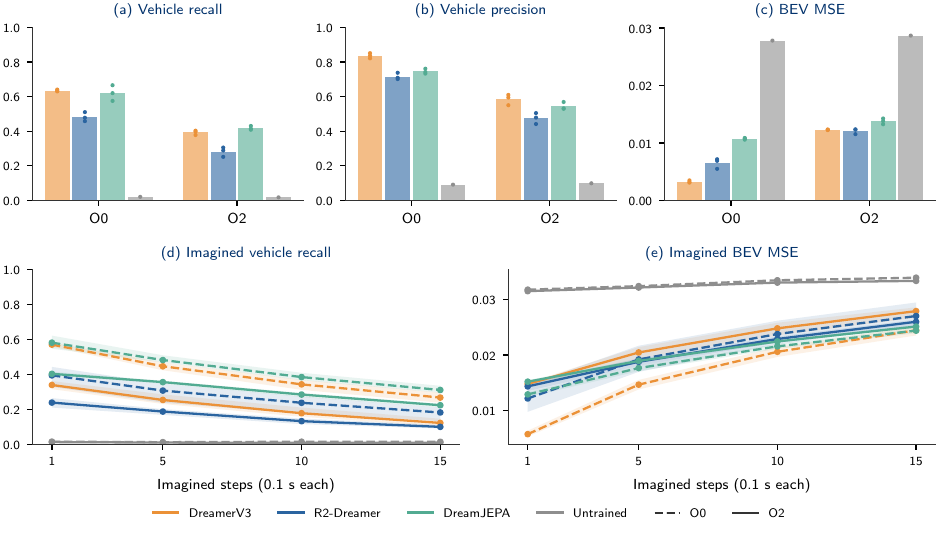}{Top: vehicle recall, vehicle precision and MSE of the BEV decoded from the posterior, by agent at O0 and O2. Bottom: vehicle recall and MSE of the BEV decoded from 1, 5, 10 and 15 imagined steps.}
  \caption{Scores of the frozen \gls{bev} decoders, averaged over open navigation and the medium left and right turns. (a) Vehicle-pixel recall, (b) vehicle-pixel precision, and (c) \gls{mse} of the \gls{bev} decoded from the posterior. Bars are the mean over seeds and dots the seeds. (d) Vehicle recall and (e) \gls{mse} of the \gls{bev} decoded from the prior after 1--15 imagined steps with the recorded actions, O0 dashed and O2 solid.}
  \label{fig:qual-decoding-metrics}
\end{figure}

\subsection{Imagination decoded to the map}
\label{app:qual-imagination}

\paragraph{Hypothesis.} The actor learns from imagined trajectories, so what matters is how many vehicles a decoder recovers from the prior over the imagination horizon, not only from the posterior. We expect DreamJEPA's lead over DreamerV3 in vehicle recall at O2 to grow with the horizon.

\paragraph{Method.} From the posterior at a test step, we roll the prior forward for 15 steps ($1.5$\,s) with the recorded actions, sampling $z$ as in imagination during training, and decode every state with the frozen \gls{bev} decoder of \cref{app:qual-decoder}. We compare the decoded maps with the recorded \gls{bev} at the same steps. We start from every fourth test step, at most 1024 starts, and exclude windows that cross the end of an episode. We report the \gls{mse} and the vehicle recall after 1, 5, 10, and 15 steps.

\paragraph{Controls.} The posterior decoded at the same steps is the reference for the prior, and the O0 models show how recall decays in rollouts that start from a map. \Cref{fig:qual-imagination} shows two rollouts, and \cref{fig:qual-decoding-metrics} (d)--(e) the scores.

\paragraph{Results.} On both turns, the gap between DreamJEPA and DreamerV3 is larger after 15 steps than after one. On the right turn, after one step, the decoders recover almost as many vehicle pixels from the camera imagination as from the posterior ($0.52\pm0.02$ against $0.56\pm0.02$ for DreamerV3 and $0.57\pm0.02$ against $0.59\pm0.01$ for DreamJEPA). After 15 steps, DreamJEPA's imagination keeps $0.28\pm0.02$ of the vehicle pixels and DreamerV3's $0.20\pm0.01$ (R2-Dreamer $0.14\pm0.02$), against $0.38$ and $0.33$ with maps. On the left turn, the recall after 15 steps is $0.35\pm0.01$ against $0.16\pm0.08$ (R2-Dreamer $0.15\pm0.01$), against $0.40$ and $0.36$ with maps. The two rollouts of \cref{fig:qual-imagination} do not show this difference. In the first, the approaching vehicle is missing from the maps decoded from every camera model, and in the second, both DreamerV3 and DreamJEPA draw the crossing vehicles. On overtaking, DreamerV3 and DreamJEPA keep the same small share ($0.11$) and R2-Dreamer less ($0.07\pm0.01$).

\begin{figure}[h]
  \centering
  \qualfigure{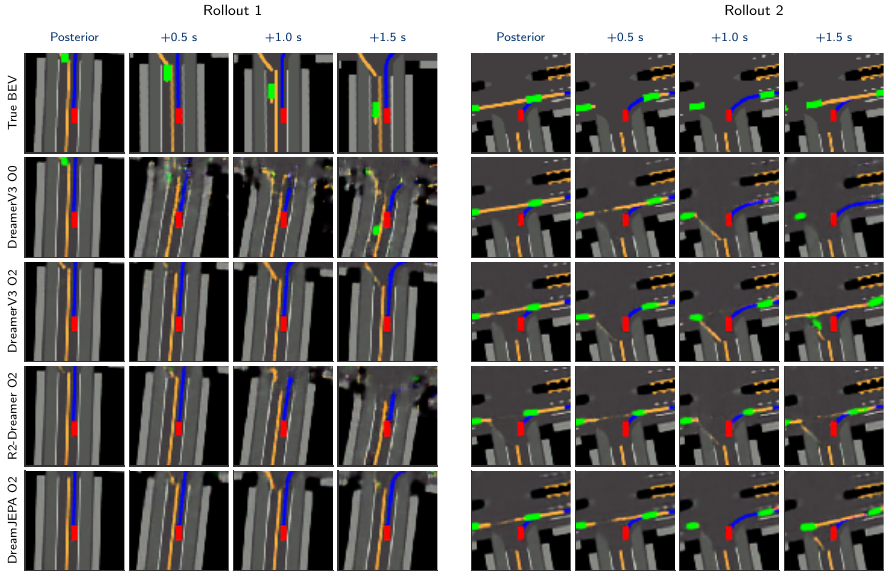}{Two test rollouts of the medium right turn side by side. Rows: true BEV, then the BEV decoded from DreamerV3 O0, DreamerV3 O2, R2-Dreamer O2 and DreamJEPA O2; columns posterior, +0.5 s, +1.0 s, +1.5 s.}
  \caption{Imagination read out as a map, for two test rollouts of the medium right turn with seed 0, side by side. Top row: the recorded \gls{bev}. Below: the \gls{bev} decoded from the posterior (first column of each rollout) and from the prior after 5, 10, and 15 steps imagined with the recorded actions, for DreamerV3 at O0 and DreamerV3, R2-Dreamer, and DreamJEPA at O2.}
  \label{fig:qual-imagination}
\end{figure}

\subsection{Latent geometry}
\label{app:qual-geometry}

\paragraph{Hypothesis.} If DreamerV3's camera latent encodes appearance more strongly than traffic, the weather preset should be easy to read from it, and neighbours in its latent space should share weather rather than traffic. For DreamJEPA, we expect lower weather accuracy and a higher occupancy score than for DreamerV3.

\paragraph{Method.} We compute the participation ratio $(\sum_i\lambda_i)^2/\sum_i\lambda_i^2$ of the covariance of the encoder output and of the posterior on the test frames, as an effective number of dimensions. We compare two $k$-nearest-neighbour readouts in the posterior space with $k=10$, from training to test frames, and Euclidean distance after centring and one global scale: the accuracy of the weather preset and the $R^2$ of the occupancy grid. \Gls{knn} readouts measure what is close in the latent space rather than what a trained probe can extract. We also embedded a fixed subsample of 1500 test frames with \gls{umap} \citep{mcinnes_umap_2018}. The embeddings show the episodes as filaments for every model and no clustering by weather or occupancy beyond the \gls{knn} scores, so we do not show them.

\paragraph{Controls.} Weather has five presets, so chance accuracy is $0.2$, and the untrained model shows how much weather a randomly initialized posterior keeps. R2-Dreamer penalizes correlations between its embedding dimensions, which can raise its participation ratio, so the ratio is not comparable with the other two objectives. \Cref{fig:qual-geometry} shows the results.

\paragraph{Results.} The neighbourhoods of DreamerV3's camera posterior are organized by weather: ten neighbours predict the weather preset with accuracy $0.52\pm0.02$ on open navigation, $0.96\pm0.02$ on the left turn, $0.93\pm0.02$ on the right turn, and $0.85\pm0.08$ on overtaking, against $0.30\pm0.06$, $0.43\pm0.04$, $0.43\pm0.03$, and $0.43\pm0.03$ for DreamJEPA and $0.33\pm0.05$, $0.63\pm0.01$, $0.60\pm0.02$, and $0.64\pm0.02$ for R2-Dreamer. The untrained network's neighbourhoods are close to chance ($0.19$--$0.26$). The same neighbourhoods predict the occupancy on the right turn worse for DreamerV3 with cameras than with maps ($R^2=0.27\pm0.01$ against $0.45\pm0.02$), but almost as well for DreamJEPA ($0.55\pm0.00$ against $0.58\pm0.01$). On the left turn, both lose ($0.46\to0.31$ and $0.73\to0.65$), and DreamJEPA's camera neighbourhoods remain the better predictor. With maps, the \gls{knn} weather accuracy of every model is close to chance, as the map does not show the weather. DreamerV3's camera posterior is also the most compact (participation ratio $20$--$23$ on every task, DreamJEPA $26$ on open navigation and $45$--$63$ on the others), so the weather is predictable from a low-dimensional posterior.

\begin{figure}[h]
  \centering
  \qualfigure{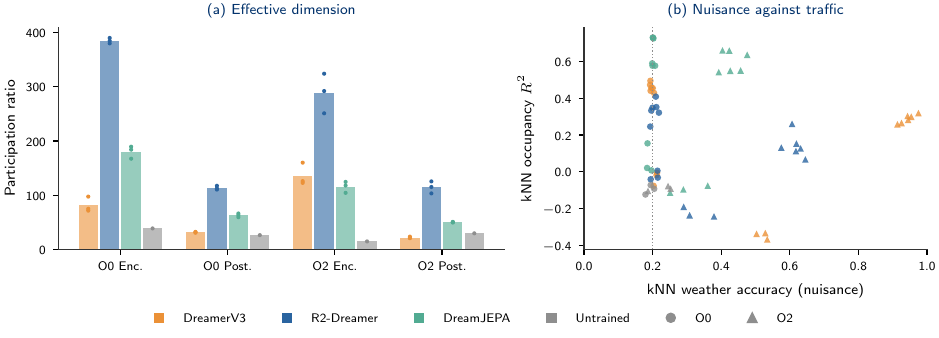}{(a) Participation ratio of embedding and posterior by agent and level. (b) kNN weather accuracy against kNN occupancy R², one point per task and seed.}
  \caption{Latent geometry, open navigation and the medium left and right turns. (a) Participation ratio of the encoder output and the posterior at O0 and O2, with bars for the mean over seeds and dots for the seeds. R2-Dreamer penalizes correlations in its embedding, so its ratio is not comparable with the others. (b) kNN accuracy of the weather preset against kNN $R^2$ of the occupancy grid in the posterior space, one point per task and seed, O0 circles and O2 triangles. Chance for weather is dotted. DreamerV3's camera posterior (orange triangles) predicts the weather best.}
  \label{fig:qual-geometry}
\end{figure}

\subsection{Route against cameras in the policy}
\label{app:qual-attribution}

At O2, the 21 route and speed scalars enter through an \gls{mlp} beside the camera encoder, and the route is the only input that says where to go on open navigation, where the destination changes every episode. DreamerV3 completes $2\%$ of the open-navigation episodes with cameras and $65\%$ with maps (\cref{tab:per-task-success}). If its O2 policy ignores the route, it can drive but not navigate. We measure the share of the policy's sensitivity that falls on the route vector against all inputs, from the occlusion saliency of \cref{app:qual-saliency}, and compare it across tasks and agents (\cref{fig:qual-saliency-shares} and \cref{tab:qual-summary}). The probes of the next route waypoints (\cref{fig:qual-probes}) show whether the route can be read from the latent state at all, so the two measurements separate a latent that drops the route from a policy that does not use it. A low route share for DreamerV3 on open navigation, with route probes comparable to DreamJEPA's, would point to the policy rather than the world model.

Both are the case. DreamerV3's policy puts $0.03\pm0.01$ of its sensitivity on the route on open navigation, less than the untrained network ($0.10$), against $0.62\pm0.07$ for DreamJEPA and $0.37\pm0.07$ for R2-Dreamer. Its world model also loses the route between the encoder and the posterior ($R^2=0.84$ to $0.17\pm0.03$) and the route can hardly be read from its imagination ($0.04\pm0.05$, \cref{app:qual-probes}), so a linear readout finds little of the route in the latent the actor is trained on. We cannot tell from these measurements whether the policy ignores the route because the latent drops it or the other way around, since both are trained together. The route share of DreamerV3 is also low on the turns, where the route may matter less because the junction is the same in every episode, and higher on overtaking ($0.19\pm0.06$).

\subsection{Overtaking as a counter-example}
\label{app:qual-overtake}

Overtaking is the one task among the four on which DreamerV3 succeeds on cameras ($96\%$) and DreamJEPA mostly fails ($36\%$). We run it through the same pipeline. If our explanation is right, DreamJEPA should score below DreamerV3 there on what it keeps better on the other tasks, for instance the vehicle being overtaken in the side and back cameras, or its position in imagination. If the analyses show the same differences on overtaking as on the other tasks, they do not explain success, and other factors must contribute, for instance the policy or the reward. \Cref{tab:qual-summary} compares the main scores across all four tasks.

Most traffic measures follow the success. On overtaking, DreamJEPA's camera posterior predicts the occupancy grid worse than DreamerV3's ($R^2=0.06\pm0.01$ against $0.17\pm0.04$), although both are close with maps ($0.25\pm0.04$ and $0.24\pm0.04$), and a frozen decoder draws fewer of the vehicles from it (object recall $0.52\pm0.03$ against $0.68\pm0.04$, pixel recall $0.21\pm0.02$ against $0.39\pm0.04$). This reverses the order on the right turn, where DreamJEPA's camera latent keeps more of the traffic. After $1.5$\,s of imagination, the decoders recover few vehicle pixels from either ($0.11$). Two measures do not follow the success. DreamJEPA's policy still attends more to vehicles ($1.61\pm0.11$ against $1.41\pm0.01$), and DreamerV3's posterior predicts the weather as well as on the other tasks (\gls{knn} accuracy $0.85\pm0.08$ against $0.43\pm0.03$). Keeping the weather therefore does not by itself make a camera agent fail. What differs for DreamerV3 on overtaking is that its policy is more sensitive to the route ($0.19\pm0.06$ against $0.02$--$0.04$ on the other tasks). R2-Dreamer lies between the two on the traffic measures (occupancy $R^2=0.10\pm0.04$, object recall $0.59\pm0.05$), attends to vehicles like DreamerV3 ($1.37\pm0.02$), and puts $0.29\pm0.03$ of its policy saliency on the route. We have one recording per task and three seeds, so these are consistent patterns, not causal evidence.

\begin{table}[h]
  \centering
  \caption{Per-task summary at O2, mean $\pm$ standard deviation over three seeds: linear occupancy $R^2$ from the posterior and after $1.5$\,s of imagination, vehicle pixel recall of the frozen \gls{bev} decoder from the posterior and after 15 imagined steps, vehicle ratio of the policy saliency, the route share of the policy saliency, and kNN weather accuracy (chance $0.2$). A single value is one seed.}
  \label{tab:qual-summary}
  \small
  \IfFileExists{tables/icwm_qual_summary.tex}{\resizebox{\linewidth}{!}{
\begin{tabular}{llccccccc}
\toprule
Task & Agent & Occ. post. & Occ. +1.5 s & Dec. recall & Imag. recall & Veh. ratio & Route share & Weather kNN \\
\midrule
Navigation & DreamerV3 & $-0.01 \pm 0.04$ & $-0.06 \pm 0.06$ & $0.08 \pm 0.02$ & $0.02 \pm 0.01$ & $1.1 \pm 0.1$ & $0.03 \pm 0.01$ & $0.52 \pm 0.02$ \\
 & R2-Dreamer & $0.04 \pm 0.03$ & $-0.07 \pm 0.01$ & $0.05 \pm 0.01$ & $0.01 \pm 0.00$ & $1.2 \pm 0.1$ & $0.37 \pm 0.07$ & $0.33 \pm 0.05$ \\
 & DreamJEPA & $0.03 \pm 0.02$ & $0.01 \pm 0.02$ & $0.06 \pm 0.03$ & $0.04 \pm 0.01$ & $1.2 \pm 0.1$ & $0.62 \pm 0.07$ & $0.30 \pm 0.06$ \\
Left turn & DreamerV3 & $0.40 \pm 0.01$ & $0.15 \pm 0.03$ & $0.53 \pm 0.04$ & $0.16 \pm 0.08$ & $1.3 \pm 0.0$ & $0.02 \pm 0.02$ & $0.96 \pm 0.02$ \\
 & R2-Dreamer & $0.31 \pm 0.04$ & $0.10 \pm 0.01$ & $0.38 \pm 0.05$ & $0.15 \pm 0.01$ & $1.1 \pm 0.0$ & $0.33 \pm 0.05$ & $0.63 \pm 0.01$ \\
 & DreamJEPA & $0.58 \pm 0.01$ & $0.32 \pm 0.01$ & $0.61 \pm 0.01$ & $0.35 \pm 0.01$ & $2.0 \pm 0.0$ & $0.22 \pm 0.01$ & $0.43 \pm 0.04$ \\
Right turn & DreamerV3 & $0.35 \pm 0.01$ & $0.15 \pm 0.01$ & $0.56 \pm 0.02$ & $0.20 \pm 0.01$ & $1.1 \pm 0.1$ & $0.04 \pm 0.00$ & $0.93 \pm 0.02$ \\
 & R2-Dreamer & $0.29 \pm 0.05$ & $0.11 \pm 0.02$ & $0.41 \pm 0.04$ & $0.14 \pm 0.02$ & $1.2 \pm 0.1$ & $0.36 \pm 0.04$ & $0.60 \pm 0.02$ \\
 & DreamJEPA & $0.49 \pm 0.01$ & $0.23 \pm 0.00$ & $0.59 \pm 0.01$ & $0.28 \pm 0.02$ & $1.9 \pm 0.3$ & $0.23 \pm 0.03$ & $0.43 \pm 0.03$ \\
Overtake & DreamerV3 & $0.17 \pm 0.04$ & $0.04 \pm 0.01$ & $0.39 \pm 0.04$ & $0.11 \pm 0.04$ & $1.4 \pm 0.0$ & $0.19 \pm 0.06$ & $0.85 \pm 0.08$ \\
 & R2-Dreamer & $0.10 \pm 0.04$ & $0.00 \pm 0.01$ & $0.28 \pm 0.06$ & $0.07 \pm 0.01$ & $1.4 \pm 0.0$ & $0.29 \pm 0.03$ & $0.64 \pm 0.02$ \\
 & DreamJEPA & $0.06 \pm 0.01$ & $0.05 \pm 0.00$ & $0.21 \pm 0.02$ & $0.11 \pm 0.01$ & $1.6 \pm 0.1$ & $0.24 \pm 0.04$ & $0.43 \pm 0.03$ \\
\bottomrule
\end{tabular}
}}{%
    \begin{tcolorbox}[colback=gray!6, colframe=gray!50, arc=2pt, boxrule=0.6pt, halign=center]
      \textcolor{gray}{Planned table \texttt{icwm\_qual\_summary} (\texttt{make tables ONLY=icwm\_qual\_summary})}\\[2pt]
      Rows: open navigation, medium left turn, medium right turn, overtaking $\times$ DreamerV3, R2-Dreamer, DreamJEPA. Columns as in the caption.
    \end{tcolorbox}}
\end{table}

\subsection{Which details the representations keep}
\label{app:qual-relevance}

\paragraph{Hypothesis.} The probes of \cref{app:qual-probes} measure how well a quantity can be read from a latent. Here we ask in which form the latent holds it. If DreamerV3's camera latent mixes the traffic with the appearance of the scene, a readout fitted on it should break when the weather changes, the weather should take up some of its main directions of variance, and removing a vehicle from the scene should change its posterior and its policy less, relative to a change of weather, than DreamJEPA's. All analyses read the posterior of the O2 models. In the \gls{rssm}, the recurrent state $h_t$ does not read $o_t$, so only the categorical state $z_t\sim q(z\mid h_t,o_t)$ carries the current observation. The first four analyses use the recordings of \cref{app:qual-recording}, and the counterfactual renders new ones.

\paragraph{Leave one weather out.} For each of the five weather presets, we fit the ridge probes and the \gls{mlp} probes with two hidden layers of \cref{app:qual-probes} on the training episodes of the other four presets and test them on every episode of the held-out preset (out of distribution) and on the test episodes of the four seen presets (in distribution, the same fit). Scores are averaged over the five held-out presets. We expect a probe that relies on the weather to read a driving quantity to lose more from the seen presets to the held-out one.

\paragraph{Principal components.} We compute the principal components of the posterior on the training episodes and fit a ridge probe on the top $k$ of them, for $k=1,2,4,\dots,256$. A quantity that a probe on a few components predicts well lies along the main directions of variation of the latent. To see what the main directions encode, we regress each of the 32 components with the largest variance on the one-hot weather preset and, separately, on all driving targets, and average the held-out $R^2$ over the components with their variance as weights. We call these the weather share and the driving share of the variance. As held-out scores, they can be slightly negative.

\paragraph{Few-shot probes and behaviour cloning.} A ridge probe on the full posterior is fitted on $n=100$, $300$, $1000$, $3000$, or $10000$ random training frames, with $n/4$ validation frames (at least 50) to select the penalty, and its score is averaged over three draws. For behaviour cloning, a ridge classifier and an \gls{mlp} predict which of the 15 actions the recording's driver chose, before the recorder replaced it with a random one, from the frozen posterior. Predicting the majority class reaches $0.24$ on open navigation and $0.30$--$0.41$ on the other tasks.

\paragraph{Counterfactual renders.} We record 40 new episodes per task with the same driver and the same $20\%$ random actions as in \cref{app:qual-recording}, but with other episode seeds. From step 16 on, a step becomes a probe frame if another vehicle is within $30$\,m, with at least 8 steps between probe frames and at most 12 per episode. At a probe frame, we freeze the simulation, with physics off for every vehicle and the traffic lights frozen, and render the same moment again: unchanged, with the nearest vehicle removed, with every vehicle within 40\,m removed, unchanged after putting the vehicles back, under each of the four other weather presets, and unchanged after restoring the weather. This gives 396 probe frames on open navigation, 480 on each turn, and 470 on overtaking. Each model encodes every render with the recurrent state $h_t$ from filtering the episode up to the probe frame, so only $z_t$ responds. We measure the Euclidean distance between the posterior class probabilities of $z_t$ for a render and for the first render, the change of the actor's log-probabilities as for the policy saliency (\cref{app:qual-saliency}), and whether the most likely action changes. The ratio divides the mean shift for removing the nearest vehicle by the mean shift for a change of weather. Dividing shifts by the mean distance between two random frames makes them comparable across models, and this scale cancels in the ratio. A ratio of 1 means that removing one vehicle changes the latent as much as changing the weather. With maps, the input does not show the weather, so the ratios are large by construction, and we report O2 only.

\paragraph{Results.} \Cref{tab:qual-relevance} lists the main scores, and \cref{fig:qual-lowo,fig:qual-pca,fig:qual-counterfactual} show them per task. On the two turns, linear probes on every camera latent predict the distance to the nearest vehicle in distribution ($R^2=0.87$--$0.98$), but DreamerV3's distance probes lose more under a held-out weather preset (\cref{fig:qual-lowo}). On the right turn, $R^2$ falls from $0.90\pm0.01$ to $0.76\pm0.06$ for DreamerV3 and from $0.95\pm0.01$ to $0.92\pm0.01$ for DreamJEPA (R2-Dreamer $0.87\to0.80$, untrained $0.82\to0.37$), and the collision probe falls from $0.24\pm0.05$ to $-0.12\pm0.30$ for DreamerV3 and from $0.55\pm0.03$ to $0.41\pm0.04$ for DreamJEPA. On the left turn, the collision probe falls from $0.26$ to $0.06$ for DreamerV3 and from $0.47$ to $0.25$ for DreamJEPA. On overtaking, DreamerV3's latent gives the distance best in distribution ($0.50\pm0.02$ against $0.41\pm0.02$), but its linear probe fails on a held-out weather preset ($-0.25\pm0.65$, one seed at $-1.00$), whereas DreamJEPA's keeps $0.31\pm0.04$. Under the held-out weather preset, an \gls{mlp} probe reaches $0.42\pm0.08$ for DreamerV3 against $0.36\pm0.11$ for DreamJEPA, so DreamerV3's latent holds the distance on overtaking, but in a form that a linear readout cannot separate from the weather. On open navigation, no linear probe predicts the distance ($R^2\le0.01$ in distribution), as none predicts the occupancy there (\cref{app:qual-probes}).

The weather explains $0.18\pm0.05$ of the variance of the 32 highest-variance principal components of DreamerV3's camera posterior on the right turn and $0.14\pm0.05$ on the left turn, against $0.01$ for DreamJEPA and $0.01$--$0.02$ for R2-Dreamer, and $0.06$ against $-0.01$ on open navigation and $0.06$ against $0.00$ on overtaking. The driving targets explain about as much of the main components of both on the turns ($0.56$--$0.57$ for DreamerV3, $0.60$--$0.61$ for DreamJEPA), so DreamerV3 does not lack directions for driving but adds directions for the weather. The probes on the top principal components show which quantities lie along the main directions (\cref{fig:qual-pca}, top). On open navigation, eight components of DreamJEPA's posterior give the route with $R^2=0.46\pm0.04$, those of DreamerV3's $0.05\pm0.03$ (R2-Dreamer $0.28\pm0.07$), and all 256 give $0.82$ against $0.16$. The distance on the turns does not follow the same pattern: DreamerV3's first components give it better ($0.71$ against $0.52$ from eight components on the right turn), and DreamJEPA's reach the same level only with 32 to 64 components. With few labels, DreamJEPA's posterior predicts more (\cref{fig:qual-pca}, bottom): from 1000 frames, its posterior predicts a collision on the right turn with $R^2=0.48\pm0.02$, DreamerV3's with $0.17\pm0.08$ (left turn $0.37$ against $0.18$), and the route on open navigation with $0.81$ against $0.14$. On overtaking, DreamerV3's posterior gives the distance better at every $n$ ($0.50$ against $0.35$ from 1000 frames). Behaviour cloning separates the agents only on open navigation, where a linear readout of DreamerV3's camera posterior predicts the driver's action worse than one of the untrained network ($0.36\pm0.01$ against $0.43$, DreamJEPA $0.48\pm0.00$, R2-Dreamer $0.41$), with the same order for \gls{mlp} readouts. On the turns and on overtaking, the linear readouts of all agents and the untrained network lie within $0.42$--$0.49$.

On both turns, removing the nearest vehicle moves DreamJEPA's camera latent about as much as a change of weather (ratio $1.05\pm0.09$ on the left turn and $1.08\pm0.17$ on the right turn), and DreamerV3's about half as much ($0.44\pm0.02$ and $0.69\pm0.01$, R2-Dreamer $0.47\pm0.03$ and $0.57\pm0.07$, untrained $0.17$ and $0.31$, \cref{fig:qual-counterfactual}). The policy ratios are $0.92\pm0.07$ against $0.11\pm0.03$ on the left turn and $0.79\pm0.20$ against $0.46\pm0.06$ on the right turn. Every DreamJEPA seed lies above every DreamerV3 seed in both ratios on both turns. DreamJEPA's most likely action changes on $21\%$ and $20\%$ of the probe frames when the nearest vehicle is removed, DreamerV3's on $6\%$ and $10\%$, and the untrained network's on $7\%$. On open navigation and overtaking, the ratios do not separate DreamJEPA from DreamerV3 (latent $0.28$--$0.33$ and $0.24$--$0.35$).

\paragraph{Limitations.} Several of these measurements are weak. Behaviour cloning is uninformative on the turns and on overtaking. Collision probes are unreliable on open navigation and overtaking, where collisions are rare: their held-out $R^2$ is negative for every model, and \cref{tab:qual-relevance} omits them. The counterfactuals do not separate DreamJEPA from DreamerV3 on open navigation and overtaking. No camera policy is invariant to the weather: a change of weather alone changes the most likely action on $14$--$30\%$ of the probe frames for every trained agent ($12$--$14\%$ for the untrained network), for DreamJEPA on the turns about as often as removing the nearest vehicle. Putting the vehicles or the weather back does not reproduce the first render exactly. Relative to the first render of each probe frame, rendering the unchanged scene again differs by a mean absolute $0.5$--$1.3$ grey levels on a scale of 0 to 255, the render after putting the vehicles back by $0.9$--$3.0$, and the render after restoring the weather by $1.5$--$6.9$, while removing the nearest vehicle changes $1.3$--$2.6$ grey levels on average and a change of weather $21$--$28$. Every variant is compared with the first render, so the shifts for a removed vehicle and for a change of weather may both contain part of this error, and the ratios do not tell how much of the shift the vehicle itself causes. \Cref{fig:qual-counterfactual} marks the ratio for the render after putting the vehicles back. On the turns, DreamJEPA's ratio for the removed vehicle is about twice this level ($1.05$ against $0.52$ on the left turn, $1.08$ against $0.58$ on the right turn), and DreamerV3's $1.4$--$1.6$ times. DreamJEPA's latent also moves more than DreamerV3's when the vehicles are only put back, so part of its higher ratio is a higher sensitivity to small changes of the scene. On open navigation and overtaking, DreamJEPA's ratio for the removed vehicle does not exceed this level ($0.33$ against $0.35$, $0.24$ against $0.28$). On 1 probe frame of the right turn and 3 of the left turn, the traffic manager destroyed a nearby vehicle before the freeze, and these frames were skipped. The other analyses rest on one recording per task, driven by a DreamerV3 map policy, the counterfactuals on 40 further episodes per task, and all on three seeds per agent.

Taken together, on the turns, the distance to the nearest vehicle transfers better to a held-out weather preset from DreamJEPA's camera latent, collisions are predictable from fewer labels, and removing a vehicle changes its latent and its policy more relative to the weather, while DreamerV3's main components also encode the weather. On open navigation, the route separates the agents and the traffic probes do not. On overtaking, DreamerV3's latent predicts the distance better in distribution and, with an \gls{mlp} readout, under a held-out weather preset, and these analyses do not explain why DreamJEPA mostly fails there.

\begin{table}[h]
  \centering
  \caption{Which details the camera latents keep, per task at O2, mean $\pm$ standard deviation over three seeds (a single value: the untrained network). Linear probes on the posterior. Dist.: $R^2$ of the distance to the nearest vehicle for probes fitted on four weather presets and tested on held-out episodes of these presets (iid) and on the fifth preset (ood). Weather var.: share of the variance of the 32 main principal components explained by the weather preset. Coll.\ $n{=}1000$: $R^2$ of a collision within 1\,s from 1000 training frames (--: no model predicts it on this task). Route $k{=}8$: $R^2$ of the next route waypoints from the top 8 principal components. BC acc.: accuracy of predicting the driver's action. CF latent and CF policy: shift of the latent and the policy when the nearest vehicle is removed from a frozen scene, over the shift when the weather changes.}
  \label{tab:qual-relevance}
  \small
  \IfFileExists{tables/icwm_qual_relevance.tex}{\resizebox{\linewidth}{!}{
\begin{tabular}{llcccccccc}
\toprule
Task & Agent & Dist.\ iid & Dist.\ ood & Weather var. & Coll.\ $n{=}1000$ & Route $k{=}8$ & BC acc. & CF latent & CF policy \\
\midrule
Navigation & DreamerV3 & $-0.08 \pm 0.09$ & $-0.34 \pm 0.03$ & $0.06 \pm 0.07$ & -- & $0.05 \pm 0.03$ & $0.36 \pm 0.01$ & $0.28 \pm 0.01$ & $0.18 \pm 0.02$ \\
 & R2-Dreamer & $0.01 \pm 0.09$ & $-0.08 \pm 0.07$ & $-0.10 \pm 0.05$ & -- & $0.28 \pm 0.07$ & $0.41 \pm 0.00$ & $0.32 \pm 0.01$ & $0.16 \pm 0.00$ \\
 & DreamJEPA & $-0.02 \pm 0.04$ & $-0.12 \pm 0.05$ & $-0.01 \pm 0.01$ & -- & $0.46 \pm 0.04$ & $0.48 \pm 0.00$ & $0.33 \pm 0.06$ & $0.19 \pm 0.05$ \\
 & Untrained & $0.00$ & $-0.07$ & $-0.01$ & -- & $0.03$ & $0.43$ & $0.23$ & $0.23$ \\
Left turn & DreamerV3 & $0.96 \pm 0.00$ & $0.88 \pm 0.04$ & $0.14 \pm 0.05$ & $0.18 \pm 0.03$ & $0.80 \pm 0.04$ & $0.45 \pm 0.00$ & $0.44 \pm 0.02$ & $0.11 \pm 0.03$ \\
 & R2-Dreamer & $0.95 \pm 0.00$ & $0.86 \pm 0.02$ & $0.01 \pm 0.00$ & $0.14 \pm 0.03$ & $0.75 \pm 0.02$ & $0.45 \pm 0.00$ & $0.47 \pm 0.03$ & $0.15 \pm 0.01$ \\
 & DreamJEPA & $0.98 \pm 0.00$ & $0.95 \pm 0.02$ & $0.01 \pm 0.00$ & $0.37 \pm 0.06$ & $0.75 \pm 0.03$ & $0.44 \pm 0.01$ & $1.05 \pm 0.09$ & $0.92 \pm 0.07$ \\
 & Untrained & $0.92$ & $-0.18$ & $0.00$ & $0.01$ & $0.24$ & $0.43$ & $0.17$ & $0.17$ \\
Right turn & DreamerV3 & $0.90 \pm 0.01$ & $0.76 \pm 0.06$ & $0.18 \pm 0.05$ & $0.17 \pm 0.08$ & $0.85 \pm 0.01$ & $0.47 \pm 0.01$ & $0.69 \pm 0.01$ & $0.46 \pm 0.06$ \\
 & R2-Dreamer & $0.87 \pm 0.01$ & $0.80 \pm 0.00$ & $0.02 \pm 0.01$ & $0.10 \pm 0.05$ & $0.79 \pm 0.02$ & $0.47 \pm 0.00$ & $0.57 \pm 0.07$ & $0.22 \pm 0.05$ \\
 & DreamJEPA & $0.95 \pm 0.01$ & $0.92 \pm 0.01$ & $0.01 \pm 0.00$ & $0.48 \pm 0.02$ & $0.77 \pm 0.02$ & $0.47 \pm 0.00$ & $1.08 \pm 0.17$ & $0.79 \pm 0.20$ \\
 & Untrained & $0.82$ & $0.37$ & $-0.01$ & $0.02$ & $0.36$ & $0.42$ & $0.31$ & $0.31$ \\
Overtake & DreamerV3 & $0.50 \pm 0.02$ & $-0.25 \pm 0.65$ & $0.06 \pm 0.02$ & -- & $0.70 \pm 0.01$ & $0.49 \pm 0.00$ & $0.26 \pm 0.00$ & $0.10 \pm 0.04$ \\
 & R2-Dreamer & $0.36 \pm 0.08$ & $0.16 \pm 0.06$ & $0.02 \pm 0.00$ & -- & $0.70 \pm 0.02$ & $0.48 \pm 0.00$ & $0.35 \pm 0.02$ & $0.17 \pm 0.02$ \\
 & DreamJEPA & $0.41 \pm 0.02$ & $0.31 \pm 0.04$ & $0.00 \pm 0.00$ & -- & $0.67 \pm 0.03$ & $0.48 \pm 0.00$ & $0.24 \pm 0.03$ & $0.08 \pm 0.01$ \\
 & Untrained & $0.37$ & $-0.42$ & $0.00$ & -- & $0.10$ & $0.48$ & $0.15$ & $0.15$ \\
\bottomrule
\end{tabular}
}}{%
    \begin{tcolorbox}[colback=gray!6, colframe=gray!50, arc=2pt, boxrule=0.6pt, halign=center]
      \textcolor{gray}{Planned table \texttt{icwm\_qual\_relevance} (\texttt{make tables ONLY=icwm\_qual\_relevance})}\\[2pt]
      Rows: open navigation, medium left turn, medium right turn, overtaking $\times$ DreamerV3, R2-Dreamer, DreamJEPA, untrained. Columns as in the caption.
    \end{tcolorbox}}
\end{table}

\begin{figure}[h]
  \centering
  \qualfigure{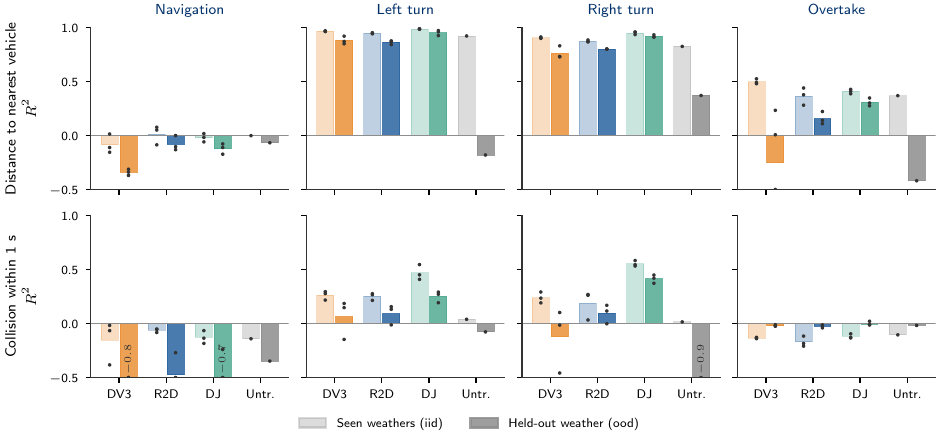}{Leave-one-weather-out probes at O2: in- and out-of-distribution R² of linear probes for the distance to the nearest vehicle and a collision within 1 s, per task and agent.}
  \caption{Leave one weather out at O2. Linear probes on the posterior, fitted on four weather presets, tested on held-out episodes of these presets (light) and on the fifth preset (dark), averaged over the five held-out presets. Top: distance to the nearest vehicle. Bottom: a collision within the next second. Bars are the mean over seeds and dots the seeds. Bars below $-0.5$ are clipped at the bottom edge and labelled with their mean. On the turns, DreamerV3's distance probes lose more under a held-out weather preset than DreamJEPA's, and on overtaking its linear distance probe fails.}
  \label{fig:qual-lowo}
\end{figure}

\begin{figure}[h]
  \centering
  \qualfigure{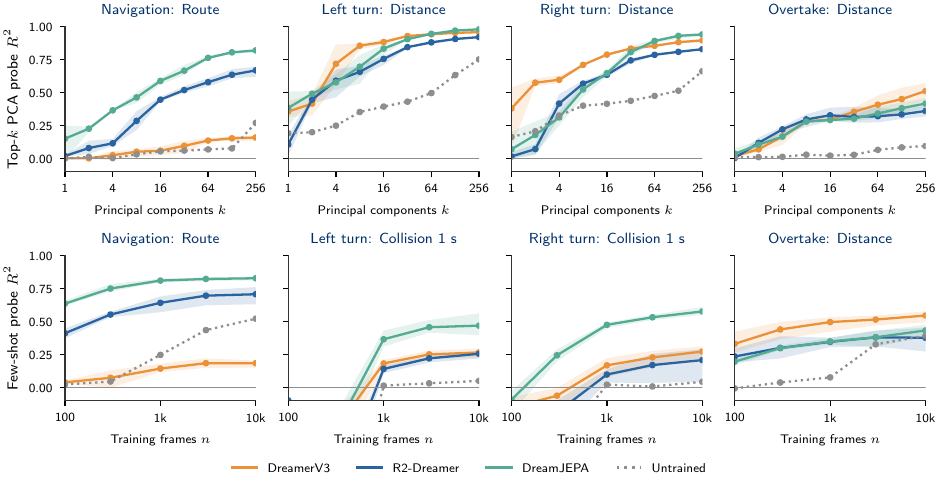}{Top: R² against the number of top principal components k of the O2 posterior. Bottom: R² against the number of training frames n.}
  \caption{Linear probes on the O2 posterior by number of principal components and of labelled frames. Top: $R^2$ of a linear probe on the top $k$ principal components of the posterior. Bottom: $R^2$ of a linear probe on the full posterior from $n$ training frames, mean of three draws. On open navigation, no linear probe predicts the distance to other vehicles, so its panels show the route. Some collision probes from $n\le300$ frames fall below the axis. Lines are the mean over seeds, bands show their range, and the dotted line shows the untrained model.}
  \label{fig:qual-pca}
\end{figure}

\begin{figure}[h]
  \centering
  \qualfigure{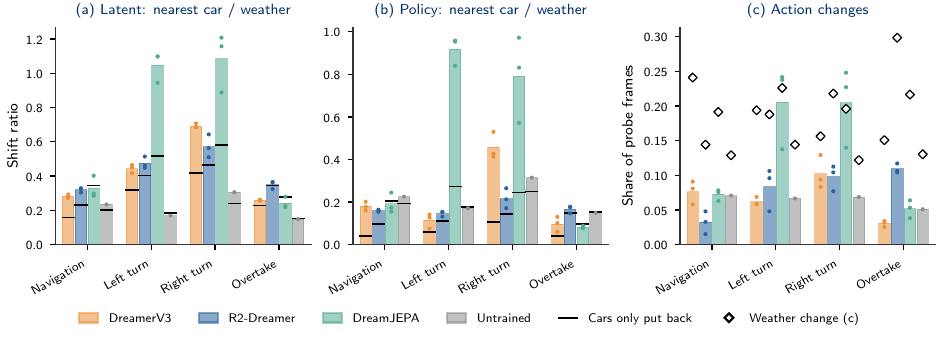}{(a), (b) Ratio of the latent and policy shift for removing the nearest vehicle over a weather change, per task and agent at O2. (c) Share of probe frames whose action changes.}
  \caption{Counterfactual renders of frozen scenes at O2. (a) Shift of the posterior class probabilities and (b) of the actor's log-probabilities when the nearest vehicle is removed, over the shift when only the weather changes. The black tick is the same ratio for the render after the vehicles were only put back, which estimates what re-rendering the frozen scene changes by itself. (c) Share of probe frames on which the most likely action changes when the nearest vehicle is removed (bars) and when the weather changes (diamonds). Bars are the mean over seeds and dots the seeds.}
  \label{fig:qual-counterfactual}
\end{figure}
}{}

\end{document}